%% file: main.tex
\documentclass[a4paper,fleqn]{cas-sc}

\usepackage[authoryear]{natbib}
\usepackage{amsmath,amssymb}
\usepackage{booktabs}
\usepackage{tikz}
\usetikzlibrary{positioning,arrows.meta,calc}

\usepackage{array}
\usepackage{xcolor}
\usepackage{soul}

\usepackage{colortbl}
\usepackage{algorithm}
\usepackage{algpseudocode}
\usepackage{float}

\begin{document}
\let\WriteBookmarks\relax
\renewcommand{\topfraction}{0.9}
\renewcommand{\bottomfraction}{0.7}
\renewcommand{\textfraction}{0.05}
\renewcommand{\floatpagefraction}{0.75}
\setcounter{topnumber}{3}
\setcounter{totalnumber}{4}

\shorttitle{Pseudonymized entity resolution with large language models}
\shortauthors{Z. Tang and M. Kejriwal}

\title[mode = title]{Pseudonymized entity resolution with large language models}

\author[1]{Zhisheng Tang}[orcid=0000-0002-7347-3701]
\cormark[1]
\ead{zhisheng@usc.edu}
\credit{Conceptualization, Methodology, Software, Investigation, Data curation, Writing -- original draft}

\author[1]{Mayank Kejriwal}[orcid=0000-0001-5988-8305]
\ead{kejriwal@isi.edu}
\credit{Conceptualization, Supervision, Writing -- review \& editing}

\affiliation[1]{organization={Department of Industrial and Systems Engineering, University of Southern California},
            city={Los Angeles},
            state={CA},
            country={USA}}

\cortext[1]{Corresponding author.}

\begin{abstract}
Entity resolution identifies the records in a dataset that refer to the same real-world entity. Large language models (LLMs) have shown great promise for this task, matching records accurately without labeled training data. The most accurate models, however, are available only as hosted services whereas many datasets, such as patient records, may not leave their organization. Local models alone are insufficient: in our experiments, they found at most about half of the true matches shown to them under a generic instruction. We propose Blueprint, a method that separates the design of a resolution from its execution. A hosted model designs the resolution by generating identity rules that state when two records denote the same entity, and blocking keys, which select the records to compare. A local model makes every matching decision, first over records, then over resolved entities (clusters of records). Unlike prior LLM-based methods, Blueprint sends the hosted model no real record. It uses a privacy filter to replace every identifying value with a synthetic value of the same form, and a validator to check every outgoing item, offering pseudonymization guarantees. On six benchmark datasets, including a new synthetic patient benchmark, using two local models, Blueprint is found to outperform the strongest of three prior LLM-based methods by 2 to 40 $F_1$ points. Where measured, rules generated from rewritten records and pairs lost at most about one point of recall against rules from real records. Blueprint thus makes hosted frontier models usable for data and applications that cannot leave their organization's boundaries.
\end{abstract}




\maketitle

\input{sections/introduction}
\input{sections/related}

\input{sections/method}
\input{sections/benchmark}
\input{sections/setup}
\input{sections/results}
\input{sections/discussion}
\input{sections/conclusion}

\section*{Declaration of competing interest}
The authors declare that they have no known competing financial interests or personal relationships that could have appeared to influence the work reported in this paper.

\section*{Data availability}
The three public benchmarks (the WDC benchmark, the Million Song Dataset and the CiteSeer--DBLP records) are available from their original sources, cited in Section~\ref{sec:setup}. The three new datasets (WDC-Four-Domains, WDC-Multi and the patient benchmark), the code that built them, including the patient generator and its documentation, the prompts, the identity rules, the designed keys and the logs of every reported run are available at \url{https://github.com/jasontangzs0/blueprint-er}.

\printcredits

\clearpage
\appendix
\input{sections/appendix}

\clearpage
\section*{Declaration of generative AI and AI-assisted technologies in the writing process}
During the preparation of this work the authors used ChatGPT (OpenAI) and Claude (Anthropic) in order to draft and edit the text and to suggest wording improvements. After using these tools, the authors reviewed and edited the content as needed and take full responsibility for the content of the publication.

\bibliographystyle{cas-model2-names}
\bibliography{references}

\end{document}

%% file: sections/introduction.tex
\section{Introduction}
\label{sec:intro}

Entity resolution (ER), also known as record linkage, deduplication and entity matching
\citep{fellegi1969theory,elmagarmid2007duplicate,christen2012data}, is the task of finding the records in a dataset
that describe the same real-world entity and grouping them into entities \citep{getoor2012entity,papadakis2021four}.
Examples include matching offers of one product across web shops, and linking the records of one patient
across hospital systems, where the records are confidential and may not leave the organization that holds them. 

\begin{figure}[pos=!t]
\centering
\resizebox{\textwidth}{!}{\input{figures/fig_intro}}
\caption{Entity resolution on six patient records. Each cell is one pair of records, named on the diagonal. (a) In
\emph{deduplication}, some records in one dataset describe the same patient ($r_1$ and $r_4$; $r_2$ and $r_5$), and
a naive pipeline compares all $n(n-1)/2$ pairs. (b) A two-stage pipeline first applies \emph{blocking}, which groups
records by a cheap key (here, birth year) and keeps only the pairs inside a block; \emph{matching} then decides each
candidate pair, and the matches define the entities (in this case, \{$r_1$, $r_4$\}, \{$r_2$,$r_5$\}, \{$r_3$\}, \{$r_6$\}).}
\label{fig1}
\end{figure}
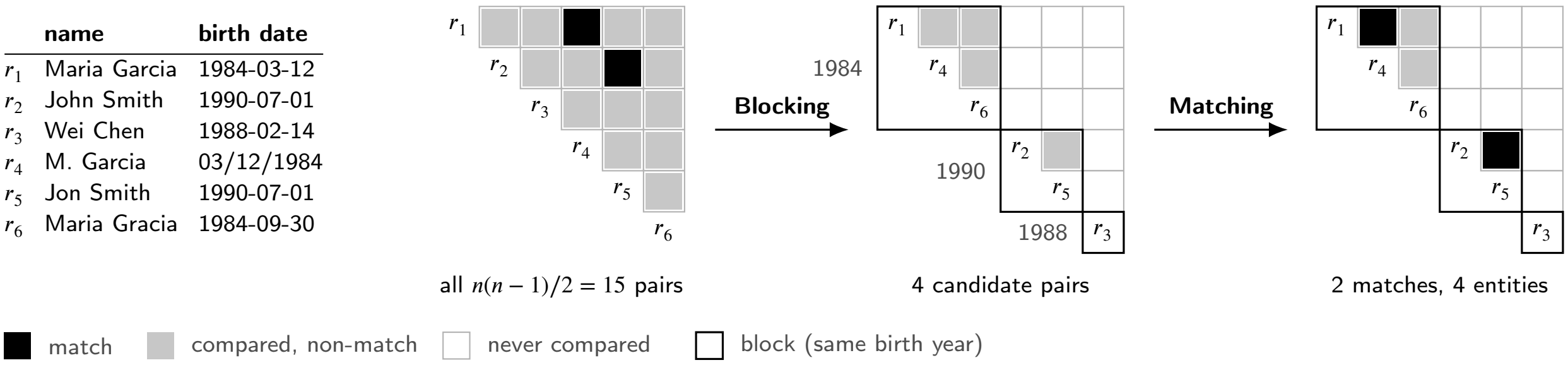

Figure \ref{fig1} (a) illustrates a common version of the problem called \textit{deduplication}, where ER must be performed on a single dataset containing $n$ records, some of which are duplicates. Even given a constant-time \textit{matching} algorithm that takes a pair of records as input and yields a (possibly probabilistic) decision on whether the pair is a match (a duplicate) or a non-match (a non-duplicate), a naive ER pipeline would have to make $n(n-1)/2$ comparisons. Naive ER hence has quadratic $O(n^2)$ time complexity, which becomes prohibitive as datasets grow, particularly when each comparison is expensive
\citep{christen2012data,papadakis2021blocking}. For this reason, practical ER architectures operate using two stages (Figure \ref{fig1} (b)): an inexpensive \emph{blocking}
stage that selects a small set of candidate pairs that have high likelihood of being matches, and a \emph{matching} stage that decides whether each
candidate pair refers to the same entity \citep{christen2012data,papadakis2021blocking,nananukul2024cost}.

In recent years, large language models (LLMs) have started to be extensively applied to the matching stage in an ER pipeline \citep{narayan2022can,fan2024batcher,peeters2025entity,wang2025match,fu2025llmcer}. LLMs are transformer networks pretrained to predict the next token over large text corpora
\citep{radford2019language,brown2020language} and tuned on instructions so that they follow a task description
written in natural language \citep{ouyang2022training}. Their input is a \emph{prompt}, which specifies the task,
the instance to be processed and, optionally, a few worked demonstrations. The model adapts to the task from this
context alone, without updates to its parameters, across tasks spanning question answering to code generation
\citep{brown2020language,bommasani2021opportunities,openai2023gpt4}. Applied to matching in an ER pipeline, an LLM can be used by presenting it a pair of records and a prompt that asks whether the pair describes the same entity. Even without any
task-specific training or supervision, prompting a powerful frontier LLM such as GPT-4 was found by researchers to perform comparably to models fine-tuned on thousands of labeled pairs \citep{narayan2022can,peeters2023using,peeters2025entity}. On some benchmarks, matching performance is now approaching a practical ceiling commensurate with human performance \citep{smith2026opensanctions}. However, the strongest of these results are
obtained with the largest models, which are available only as expensive hosted services with few privacy guarantees and limited user control. 

Consequently, such models cannot be used directly on datasets that policy or regulation keeps within the organization that holds them, as is the case for many patient records, customer files and supplier catalogs. This constraint motivates the literature on
privacy-preserving record linkage \citep{vatsalan2013taxonomy,christen2020linking,gkoulalas2021modern}. An organization bound by such a policy can use LLMs for ER only by running open-weight models locally, typically of modest size \citep{openai2025gptoss}, and without demonstrations or matching rules, such models have been found to be less accurate at ER than the strongest hosted ones \citep{peeters2025entity}. 

In such settings, existing LLM-based pipelines exhibit three limitations. The first limitation concerns \textit{privacy}. Existing pipelines submit the records they resolve to the model that judges them. Under such a constraint, the
pipeline is confined to the local model, and to the best of our knowledge, there exists no existing matching method that is able to use a hosted model without transmitting privacy-protected records to it. 

The second limitation concerns the \textit{matching instruction}. Current prompts specify the matching criterion as a
single generic instruction, e.g., by asking whether two descriptions refer to the same product, although the actual criterion depends on the type of entity and on the conventions of the dataset: a watch is identified by its
reference number, whereas a song is identified by its title and artist while its release, year and duration may
legitimately differ \citep{peeters2023wdcmulti,bertin2011million}. A generic prompt conveys none of these
conventions, and the model is left to infer them from just the input records. 

The third limitation concerns \textit{candidate generation and 
decision consistency}. The LLM is used only for matching, while the candidate pairs it receives are still
produced by conventional blocking methods, e.g., nearest-neighbor search over embeddings
\citep{fu2025llmcer,steiner2026automatic}. When the model is invoked once for every candidate pair, the number of model calls, and therefore the \textit{cost} of a run, is largely determined by the blocker rather than by the
matcher \citep{nananukul2024cost,shah2025efficient}. Moreover, the matching decision for each such call is made in isolation, so the resulting
decisions may contradict one another: records $a$ and $b$ may be matched, as may $b$ and $c$, while $a$ and $c$ are not \citep{wang2025match}. Transitive closure restores consistency, but it cannot recover duplicates that no single decision links. While recent methods place several records in one prompt to reduce the number of calls
\citep{fan2024batcher,wang2025match,fu2025llmcer}, they still run into the limitation that (potentially duplicate) records placed in different prompts remain unresolved.

To address these limitations, we propose Blueprint (Figure \ref{fig:loop}), an ER architecture that pseudonymizes everything it sends to the hosted model and whose number of model calls grows linearly with the number of records. Blueprint is based on three principles, each addressing one of the three limitations:
\begin{enumerate}
\item The first principle is that \textit{designing} the resolution requires broad knowledge and reasoning but not the actual values of record attributes. Once the resolution is designed, \textit{executing} it, i.e., applying it to each pair, can be performed by a less capable model. Hence, Blueprint separates the two tasks. A \emph{privacy filter} within the organization rewrites every record sent for design with synthetic values of the same form, so that a {hosted model} can design the resolution without access to any real record. A {local model} then executes the design within the organization that holds the data. 
\item The second principle is that the matching criterion being designed explicitly incorporates knowledge about the type of entity. This knowledge can be stated explicitly once per dataset rather than being left for the local model to infer in every
call. The hosted model encodes the criterion as a set of \emph{identity rules}, a practice known to improve weaker language models
\citep{peeters2025entity}. It derives these rules from unlabeled near-duplicate pairs as well as from individual
records \citep{fellegi1969theory,winkler1988using}.
\item The third principle is that candidate generation
can itself be designed from evidence, and that matching should be executed over entities (clusters of records) rather than over records
alone. A first pass over the records, called the \emph{record round}, yields decisions using which the hosted model writes
\emph{blocking keys} for the dataset. As modern blocking-key learners can derive keys from automatically obtained training
pairs \citep{kejriwal2013unsupervised}, this step reduces the dependence on the \textit{a priori} configuration of blocking that \citet{papadakis2021blocking} identify as an open problem. The record round, however, still uses a conventional blocker configured in advance. A second pass, called the \emph{entity round}, then compares the resolved entities, each represented by a merged record \citep{benjelloun2009swoosh}, such that decisions made
independently at the record level are reconsidered at the cluster-level of entities.
\end{enumerate}

We evaluate Blueprint on six datasets spanning products, songs, citations and patient records. They contain 10,000 to 51,301 records, and the three larger ones match the largest dataset on which we found a prior study using an LLM for matching \citep{fu2025llmcer}. We compare its performance to
 three LLM-based baseline methods proposed in the literature, and run our method using the same local models
\citep{wang2025match,fan2024batcher,fu2025llmcer}. Our first empirical research question investigates how Blueprint compares with
these methods in accuracy and in cost. We show that it outperforms the strongest baseline on every dataset, by 2 to 28 $F_1$ points with an open-weight local model and by 4 to 40 points with a closed one.
The second empirical question explores the
evidence that Blueprint's identity rules require. We find that near-duplicate pairs were necessary on the dataset where identity is a convention (\textit{Songs} dataset), whereas individual records sufficed where identity follows from general knowledge (\textit{WDC} dataset). The third empirical question quantifies the costs associated with the privacy filter.
With rewritten pairs included, the rules perform within about a point of recall of rules written from real records
alone, or better. In each run, the hosted model receives 600 rewritten records and 209 to 1,201 rewritten pairs, which correspond to at most 2\% to 11\% of a dataset's records, depending on the dataset. No rewritten record contains an identifying value of its source record, as defined in Section~\ref{sec:method-filter}.

We enumerate key contributions below:
\begin{enumerate}
\item We formulate LLM-based ER under a privacy constraint as the
  separation of design from execution, and propose Blueprint, an architecture where a hosted model designs the resolution as
  identity rules and blocking keys without access to any real record, and a local model executes it, first over records and then over partially resolved entities (record clusters).
\item A form-preserving pseudonymization of the hosted model's inputs, with a guarantee
  that is stated explicitly and enforced on every outgoing item, along with a measurement of what it costs in
  accuracy relative to what is sent.
\item A synthetic patient-linkage dataset of 50,043 records with exact gold labels and
  clerical errors at rates calibrated to a real linkage study, capturing the privacy-bound case that motivates the method,
  for which no dataset with gold labels and realistic variation is publicly available.
\item An evaluation on six datasets against three prior LLM-based methods, with
  ablations of the rules' inputs and of the entity round, in which Blueprint is found to be the most accurate method on every
  dataset with both local models, and which identifies near-duplicate pairs, rather than individual records,
  as the evidence that carries a dataset's conventions of identity.
\end{enumerate}

The remainder of the paper is structured as follows. We begin by reviewing related work (Section~\ref{sec:related}), followed by a detailed description of Blueprint
(Section~\ref{sec:method}). The patient benchmark is described in Section~\ref{sec:benchmark}. Section~\ref{sec:setup} describes the experimental setup, Section~\ref{sec:results} reports the results, Section~\ref{sec:discussion} discusses them, and Section~\ref{sec:conclusion} concludes.

%% file: figures/fig_intro.tex
\color{black}%
\begin{tikzpicture}[x=1cm,y=1cm,font=\sffamily\footnotesize,
  cell/.style={draw=black!30,fill=white},
  blk/.style={draw,black,semithick},
  key/.style={font=\sffamily\scriptsize,black!70},
  flow/.style={-{Latex[length=2mm,width=1.6mm]},semithick},
  steplab/.style={font=\sffamily\scriptsize\bfseries,above},
  panel/.style={font=\sffamily\footnotesize\bfseries,anchor=west,inner sep=0pt},
  capt/.style={font=\sffamily\scriptsize,anchor=north,align=center}]
\def\erCell{0.43}
\newcommand{\erGrid}[2]{%
  \foreach \lab [count=\i] in {#2} {%
    \node[font=\sffamily\scriptsize] at ({(\i-0.5)*\erCell},{-(\i-0.5)*\erCell}) {$r_{\lab}$};
    \foreach \j in {1,...,6} {\ifnum\j>\i
      \coordinate (#1-\i-\j) at ({(\j-0.5)*\erCell},{-(\i-0.5)*\erCell});
      \draw[cell] ({(\j-1)*\erCell},{-(\i-1)*\erCell}) rectangle ++(\erCell,-\erCell);\fi}}}
\newcommand{\erPaint}[4]{\fill[#4] ({(#3-1)*\erCell+0.025},{-(#2-1)*\erCell-0.025}) rectangle ++({\erCell-0.05},{-\erCell+0.05});}
\node[anchor=west,inner sep=0pt] at (0,-1.29) {\scriptsize
\renewcommand{\arraystretch}{1.15}%
\begin{tabular}{@{}l@{\hspace{6pt}}l@{\hspace{6pt}}l@{}}
 & \textbf{name} & \textbf{birth date}\\[1pt] \hline
$r_1$ & Maria Garcia & 1984-03-12\\
$r_2$ & John Smith & 1990-07-01\\
$r_3$ & Wei Chen & 1988-02-14\\
$r_4$ & M.\ Garcia & 03/12/1984\\
$r_5$ & Jon Smith & 1990-07-01\\
$r_6$ & Maria Gracia & 1984-09-30\\
\end{tabular}};
\node[panel] at (0,0.6) {(a) Deduplication};
\begin{scope}[shift={(4.55,0)}]
  \erGrid{a}{1,2,3,4,5,6}
  \foreach \i in {1,...,6} \foreach \j in {1,...,6} {\ifnum\j>\i \erPaint{a}{\i}{\j}{black!22}\fi}
  \erPaint{a}{1}{4}{black} \erPaint{a}{2}{5}{black}
  \node[capt] at ({3*\erCell},{-6*\erCell-0.12}) {all $n(n-1)/2 = 15$ pairs};
\end{scope}
\node[panel] at (8.0,0.6) {(b) Two-stage ER};
\draw[flow] (7.45,-1.29) -- node[steplab] {Blocking} (8.85,-1.29);
\begin{scope}[shift={(9.15,0)}]
  \erGrid{b}{1,4,6,2,5,3}
  \erPaint{b}{1}{2}{black!22} \erPaint{b}{1}{3}{black!22} \erPaint{b}{2}{3}{black!22} \erPaint{b}{4}{5}{black!22}
  \draw[blk] (0,0) rectangle ({3*\erCell},{-3*\erCell}); \node[key,anchor=east] at (-0.04,{-1.5*\erCell}) {1984};
  \draw[blk] ({3*\erCell},{-3*\erCell}) rectangle ({5*\erCell},{-5*\erCell}); \node[key,anchor=east] at ({3*\erCell-0.04},{-4*\erCell}) {1990};
  \draw[blk] ({5*\erCell},{-5*\erCell}) rectangle ({6*\erCell},{-6*\erCell}); \node[key,anchor=east] at ({5*\erCell-0.04},{-5.5*\erCell}) {1988};
  \node[capt] at ({3*\erCell},{-6*\erCell-0.12}) {4 candidate pairs};
\end{scope}
\draw[flow] (12.05,-1.29) -- node[steplab] {Matching} (13.45,-1.29);
\begin{scope}[shift={(13.75,0)}]
  \erGrid{c}{1,4,6,2,5,3}
  \erPaint{c}{1}{2}{black} \erPaint{c}{1}{3}{black!22} \erPaint{c}{2}{3}{black!22} \erPaint{c}{4}{5}{black}
  \draw[blk] (0,0) rectangle ({3*\erCell},{-3*\erCell});
  \draw[blk] ({3*\erCell},{-3*\erCell}) rectangle ({5*\erCell},{-5*\erCell});
  \draw[blk] ({5*\erCell},{-5*\erCell}) rectangle ({6*\erCell},{-6*\erCell});
  \node[capt] at ({3*\erCell},{-6*\erCell-0.12}) {2 matches, 4 entities};
\end{scope}
\begin{scope}[shift={(0,-3.55)}]
  \fill[black] (0,-0.14) rectangle ++(0.28,0.28); \node[key,anchor=west] at (0.35,0) {match};
  \fill[black!22] (1.5,-0.14) rectangle ++(0.28,0.28); \node[key,anchor=west] at (1.85,0) {compared, non-match};
  \draw[black!30] (4.6,-0.14) rectangle ++(0.28,0.28); \node[key,anchor=west] at (4.95,0) {never compared};
  \draw[blk] (7.25,-0.14) rectangle ++(0.28,0.28); \node[key,anchor=west] at (7.6,0) {block (same birth year)};
\end{scope}
\end{tikzpicture}

%% file: sections/related.tex
\section{Related work}
\label{sec:related}

This section reviews the LLM-based systems most closely related to Blueprint, followed by the three areas on which its design draws (privacy, matching knowledge and candidate generation) and the datasets available for patient linkage.

\subsection{LLM-based entity resolution}

Prompted LLMs have achieved record-matching performance comparable to that of fine-tuned models \citep{narayan2022can,peeters2023using}, and
subsequent work has focused primarily on the matching operation itself. One line of work focuses on reducing inference cost:
\citet{nananukul2024cost} measure accuracy against cost for unsupervised ER, BatchER packs several pairs into one
prompt and selects demonstrations for them \citep{fan2024batcher}, and \citet{wang2025match} compare matching one
pair, and comparing two candidates and selecting matches from a list, finding selection both more accurate and cheaper.
A second line of work adapts smaller open-weight models to the task \citep{zhang2024jellyfish,zhang2024anymatch}. LLM-CER extends beyond pairwise prompting by having the model partition sets of approximately nine records, combining the partitions hierarchically
\citep{fu2025llmcer}. At the pipeline level, \citet{smith2026opensanctions} report the pairwise decision
near a ceiling and direct effort toward blocking, clustering and review, \citet{steiner2026automatic} build an
end-to-end pipeline around a large hosted model, and \citet{papadakis2026agentic} propose a planner that selects
among existing blockers with the help of a domain expert.

These systems share three design characteristics that Blueprint addresses differently. The model responsible for matching receives the records themselves, so
a hosted model cannot be used on data that may not leave its holder. The matching criterion is specified in the prompt through either generic instructions or demonstrations. Finally, candidates are produced by a blocker configured before inference, thereby fixing the number of model calls \citep{shah2025efficient}. The following subsections examine each of these design choices in turn. Table~\ref{tab:related} summarizes the comparison among three state-of-the-art LLM-based systems most closely related to Blueprint. As shown therein, none uses a hosted model without exposing real records to it, generates its own matching rules, or derives candidate-generation strategies from its own matching decisions.

\begin{table}[tbp]
\caption{LLM-based resolution systems closest to Blueprint. In the third column, \emph{fixed} means that the candidates are determined before matching begins and are not changed by the method. The last column reports whether the system can use a
hosted language model without sending it a real record.}
\label{tab:related}
\small
\renewcommand{\arraystretch}{1.2}
\begin{tabular}{@{}>{\raggedright\arraybackslash}p{2.8cm}>{\raggedright\arraybackslash}p{3.1cm}>{\raggedright\arraybackslash}p{3.5cm}>{\raggedright\arraybackslash}p{3.6cm}>{\centering\arraybackslash}p{1.7cm}@{}}
\toprule
\textbf{System} & \textbf{Unit of one call to the matcher} & \textbf{Candidates from} & \textbf{What the model generates} & \textbf{Hosted model receives no real record} \\
\midrule
\textbf{Select prompt}\newline {\footnotesize\citep{wang2025match}} & A target and its candidate list & An upstream blocker, fixed & Match decisions & $\times$ \\
\textbf{BatchER}\newline {\footnotesize\citep{fan2024batcher}} & A batch of pairs & Given pairs, fixed & Match decisions & $\times$ \\
\textbf{LLM-CER}\newline {\footnotesize\citep{fu2025llmcer}} & A set of about nine records & Hashing over embeddings, fixed & A partition of the set of records & $\times$ \\
\midrule
\rowcolor{black!8} \textbf{Blueprint}\newline {\footnotesize (this work)} & A record or an entity and its candidate list & A conventional blocker, with keys generated by the hosted model & Identity rules, blocking keys, merged records, match decisions & $\checkmark$ \\
\bottomrule
\end{tabular}
\end{table}

\subsection{Privacy-preserving linkage and de-identification}

ER over data that cannot be shared has an established literature centered on methods that allow parties to compare records without revealing their underlying values, including Bloom-filter encodings of names and dates
\citep{schnell2009bloom} and secure multi-party protocols, surveyed by \citet{vatsalan2013taxonomy}
and \citet{gkoulalas2021modern}, with a book-length treatment by \citet{christen2020linking}. These methods protect the linkage process itself across parties. Blueprint considers a different setting: a single organization holds the data, matching is
performed within it by a local model, and a hosted model receives only the information required to design the resolution procedure.

Because values are replaced before transmission to the hosted model, the privacy filter is most closely related to work on de-identification. Clinical text is de-identified by replacing detected identifiers with realistic
surrogates, such that an identifier the detector misses is concealed among them \citep{carrell2013hiding}. The same
approach has been applied to prompts, where a local model masks or substitutes private entities before a hosted model
is called \citep{chen2023hide,edemacu2024privacy}; the closest analogue is privacy-conscious delegation for
conversational assistants, in which a local model rewrites a user's request before a hosted model answers it
\citep{li2025papillon}. Such methods provide primarily syntactic protection. Formal privacy definitions provide stronger guarantees: $k$-anonymity
requires each released record to be indistinguishable from at least $k-1$ others \citep{sweeney2002kanonymity}, and
differential privacy bounds the influence of any single record on what is released \citep{dwork2006calibrating}.
Blueprint's filter provides neither guarantee, and \citet{staab2024beyond} show that LLMs can infer personal attributes from text that
carries no explicit identifier; accordingly, we characterize its guarantee as \textit{pseudonymization} 
(Section~\ref{sec:method-filter}). To the best of our knowledge, no prior LLM-based ER method separates the design of the resolution procedure from its execution in this manner.

\subsection{Matching knowledge}

ER methods necessarily require a ``matching'' specification, explicit or learned, of what constitutes identity between records. In probabilistic record linkage, this specification takes the form of field-level agreement weights, proposed by \citet{newcombe1959automatic} and formalized by
\citet{fellegi1969theory}, and estimated from record pairs without labels \citep{winkler1988using,herzog2007data}.
Supervised matchers instead learn the matching criterion from labeled record pairs. Ditto, a pretrained Transformer fine-tuned on serialized record pairs, serves as a representative approach \citep{li2020deepentity}. For prompted LLMs, \citet{peeters2025entity} study
prompt wording, in-context examples, matching rules and fine-tuning; rules written by hand for a domain or
generated by GPT-4 from labeled training pairs did not help GPT-4 but raised weaker open-weight models by 3 to 17 $F_1$ points. \citet{zhang2026metarule} induce natural-language rules from scarce labels, cluster them into reusable
meta-rules and retrieve the relevant ones at inference.

Across these approaches, matching knowledge is either specified manually or derived from pairs of real records that are labeled, except when performing
probabilistic linkage. Blueprint's identity
rules are most closely related to those of \citet{peeters2025entity}. They differ in three respects: the rules are defined separately for each entity type, derived from unlabeled near-duplicate pairs as in probabilistic linkage, and generated by a model that does not access the underlying data. Much of prior work tends to assume only one entity type. In contrast, Blueprint automatically assigns each record to an entity type and matches under rules specific to that type.

\subsection{Candidate generation and entity-level resolution}

Blocking emerged as a distinct stage of the ER pipeline with the merge/purge framework \citep{hernandez1995merge}. Blocking methods range from more classic techniques such as
sorted neighborhoods, canopies, $q$-gram joins and locality-sensitive hashing
\citep{mccallum2000efficient,gravano2001approximate,broder1997resemblance,christen2012survey} to schema-agnostic
token blocking with meta-blocking approaches \citep{papadakis2011efficient,papadakis2014metablocking,papadakis2020jedai} and
nearest-neighbor retrieval over embeddings \citep{thirumuruganathan2021design,brinkmann2024scblock}. Top-$k$ TF--IDF blocking outperforms eight state-of-the-art blockers, including learned dense ones \citep{paulsen2023sparkly}, and Blueprint's
record round is based on a lexical blocker implementing similar principles. Surveys of ER 
\citep{christophides2021overview,papadakis2021four,binette2022almost}, as well as more recent work on progressive matching
\citep{maciejewski2025progressive} retain the two-stage structure of ER, of which the first stage is blocking. These methods require blocking keys or neighborhood sizes to be specified before resolution begins, and \citet{papadakis2021blocking} specifically identify this a priori
configuration as an important issue. Two lines of work address this limitation. Blocking-scheme learners derive keys from labeled
pairs \citep{michelson2006learning,bilenko2006adaptive} or from automatically generated weak labels
\citep{kejriwal2013unsupervised}, and automatic configuration searches the parameters of a pipeline built on pre-trained language models \citep{nikoletos2025auto}. Blueprint's designed keys are most closely related to the first line of work, with two differences: the evidence consists of
decisions produced by an initial matching round, and the keys are generated by a language model as executable functions, rather than being selected from a
fixed space of predicates. Existing LLM-based pipelines instead rely on a fixed blocking index
\citep{fu2025llmcer,steiner2026automatic}; we found no prior work in which a language model writes flexible and executable blocking keys.

Pairwise decisions must also be reconciled into a consistent partition. Merge-based resolution compares merged
records instead of single records, so that the information accumulated in a cluster informs later comparisons
\citep{benjelloun2009swoosh}, and collective resolution propagates decisions between related records
\citep{bhattacharya2007collective}; \citet{niknam2022role} argue that blocking recall should therefore be measured after transitive closure. Among the LLM-based systems discussed above, only LLM-CER performs resolution beyond the initial pairwise decision, merging clusters over
the records nearest each cluster's centroid \citep{fu2025llmcer}; the \textit{select} prompt of \citet{wang2025match}, which Blueprint's record round extends, operates only at the record level. Blueprint's entity round extends this merge-based principle to LLM matching: each resolved entity is represented by a merged record and compared with the entities that share a
designed key.

\subsection{Datasets for patient linkage}
\label{sec:related-testdata}

ER methods have long been evaluated on synthetic person records because privacy constraints often preclude the release of real records. The
\textit{Febrl} generator \citep{christen2008febrl} and its successor \textit{GeCo} \citep{tran2013geco} corrupt clean records
with typographical, phonetic and optical-character errors at rates set by the user, and the Leipzig voter
datasets apply the same corruption to real names and localities at a scale of millions of records
\citep{saeedi2017comparative}. These datasets primarily introduce string-level perturbations independently across fields, leave error rates to the user, and have been characterized as too clean and too well separated to discriminate effectively among methods
\citep{binette2022almost}. More recent population simulators capture richer sources of variation: \textit{pseudopeople} models households, twins,
moves and deaths and generates seven administrative record layouts with known ground-truth identities \citep{haddock2024pseudopeople}. Similarly, the Leipzig framework tags each generated pair with the type of variation it carries, such as a name change or a
move among them \citep{rohde2025pprl}. However, neither generates patient-registration records nor calibrates its error rates against empirical measurements from patient data. Studies that empirically measure such error rates necessarily rely on institutionally held records that cannot be publicly released, from the discrepancies of 398,939 confirmed duplicate pairs \citep{just2016patient} to a study of language models on cancer-registry records \citep{beheshti2025leveraging}, and hence do not release the underlying records. We found no public dataset of patient registrations that combines an exact gold standard, errors calibrated to empirically measured rates, and events known to challenge real-world patient matching, including name changes, moves, and twins. The benchmark introduced in Section~\ref{sec:benchmark} is designed to fill this gap.



%% file: sections/method.tex
\section{Blueprint}
\label{sec:method}

\subsection{Problem setting}
\label{sec:method-setting}

Let $R=\{r_1,\dots,r_n\}$ be a dataset of records over a fixed attribute set $A$, where every record $r$ has a
value $r[a]$, possibly empty, for each $a\in A$. Two records are duplicates when they denote the same real-world
entity at the level of identity the dataset uses. The task is to produce, without labels, a partition
$\mathcal{P}=\{C_1,\dots,C_m\}$ of $R$ into entity clusters. The dataset is held by a single organization, which has access to two language models: a large model offered only as a hosted service outside the organization (the \emph{hosted model}) and a smaller model that it runs locally (the \emph{local model}). The hosted
model may be used under one constraint: a record may enter a prompt sent to it only in rewritten form, and the rewrite may contain no identifying value of that record (as defined in Section~\ref{sec:method-filter}).

\subsection{Overview}

\begin{figure}[pos=H]
\centering
\resizebox{\textwidth}{!}{\input{figures/fig_approach}}
\caption{An architectural illustration of Blueprint. The dashed line is the organization boundary. Above it, the hosted model is called twice
per dataset: \textsc{DesignRules} returns the identity rules $(K,\kappa,\iota)$ (step 0) and \textsc{DesignKeys}
returns the blocking key functions $F$ (step 2). All of its inputs pass through the privacy filter $\Phi$:
the samples $S$ and $N$ for the rules, and the evidence $E$ from the record round for the keys. Below the line, the
local model makes every matching decision on real records: the record round (step 1) compares each record with the candidates of a conventional blocker $B_0$, and the entity round (step 3) compares each unit of the resulting
partition, shown as its representative, against the units that share a key string with it. The output is the
partition $\mathcal{P}$ with a representative $\rho(C)$ for every cluster.}
\label{fig:loop}
\end{figure}
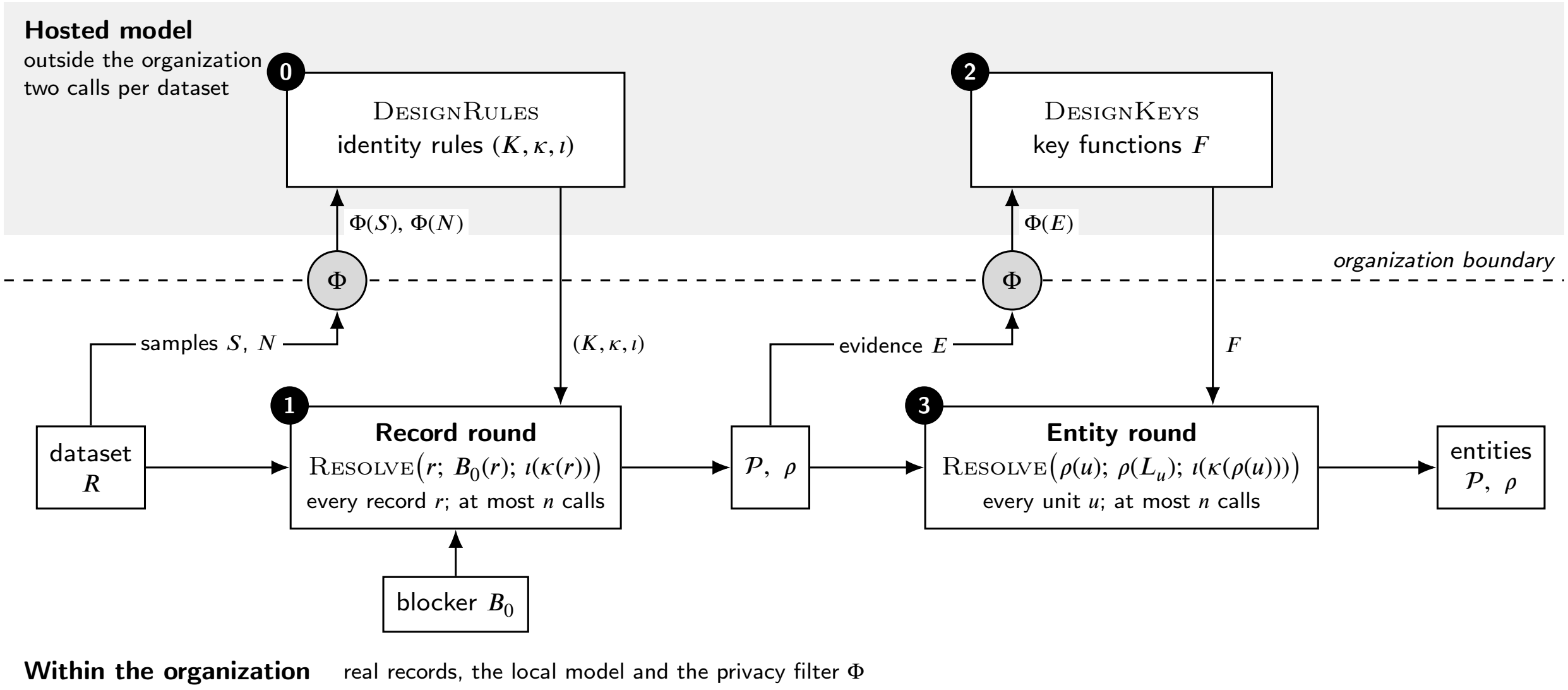

Blueprint separates the design of the resolution procedure from its execution (Figure~\ref{fig:loop}). Design comprises two decisions: the criterion by which two records of the dataset denote the same entity, and the choice of which records to compare. In two \emph{design calls} per dataset, the hosted model makes both decisions from rewritten data only and expresses them as identity rules and blocking keys. Execution, in contrast, is the matching itself: the local model performs it in two rounds, each of which compares every target with its candidates. A \emph{privacy filter} $\Phi$ rewrites every record and pair before it enters a design prompt, so that the privacy constraint holds for every design call. The filter consists of a language model run locally (the \emph{filter model}) and a rule-based \emph{validator}. The privacy filter rests on the premise that the identity rules and blocking keys depend on the form of the data rather than on its values. The identity rules state the matching
criterion once per dataset rather than leaving it to be inferred in each model call. The blocking keys are designed from evidence rather than configured in advance, and the entity round uses them to extend the resolution from records to entities.

More technically, the procedure consists of four steps interweaving calls to the hosted and local models, as shown in the figure and also in Algorithm~\ref{alg:loop}. First, the hosted model generates the identity rules before matching begins, without seeing any actual attribute values. Second, the local model resolves the records in the \emph{record round} and produces a \emph{representative} (a merged record) for every cluster it forms. Third, the hosted model derives the blocking keys from the decisions of that round, again without seeing any actual attribute values. Finally, the local model resolves the resulting entities in the \emph{entity round}. A merge made in either round is never undone. The remainder of this section first describes the privacy filter, through which both design calls pass, and then the identity rules, the record round, the designed blocking keys and the entity round. Parameter values are collected in
Table~\ref{tab:settings}, and the prompts are reproduced in Appendix~\ref{app:prompts}.

\begin{algorithm}[tbp]
\caption{Blueprint: a record round and an entity round. $\Phi$ is the privacy filter. The two \textsc{Design} steps are calls to the hosted model; every other step runs locally.}
\label{alg:loop}
\begin{algorithmic}[1]
\Require dataset $R$, attributes $A$, record-round blocker $B_0$, block cap $c$, selectivity $s$
\State $S \gets$ random sample of $R$;\quad $N \gets$ sample of rank-one neighbor pairs under $B_0$
\State $(K,\kappa,\iota) \gets \textsc{DesignRules}\big(A,\ \Phi(S),\ \Phi(N)\big)$ \Comment{types, classifier, one card per type}
\State $\mathcal{P} \gets \{\{r\}: r\in R\}$
\State $\mathcal{B}_1 \gets B_0(R)$ \Comment{one list per record with a mutual neighbor: the record and its ranked candidates}
\ForAll{lists $(r; q_1,\dots,q_j)\in\mathcal{B}_1$} \Comment{anchored resolution by the local model}
  \State $(M_r, \rho_r) \gets \textsc{Resolve}\big(r;\ q_1,\dots,q_j;\ \iota(\kappa(r))\big)$ \Comment{selected candidates and a representative}
\EndFor
\State $\mathcal{P} \gets$ transitive closure of $\{(r,q): q\in M_r\}$;\quad $\rho(C)$ from the $\rho_r$ of $C$'s members \Comment{end of the record round}
\State $F \gets \textsc{DesignKeys}\big(A,\ \Phi(\text{evidence of the record round})\big)$ \Comment{blocking key functions}
\State $U \gets \mathcal{P}$, each cluster $C$ shown as $\rho(C)$;\quad discard every key string held by more than $s$ units
\ForAll{units $u\in U$} \Comment{the entity round: the same anchored resolution over the resolved entities}
  \State $L_u \gets$ the units sharing a key string with $u$, ranked by shared strings then by $B_0$'s score, at most $c-1$
  \State $(M_u, \rho_u) \gets \textsc{Resolve}\big(\rho(u);\ \rho(L_u);\ \iota(\kappa(\rho(u)))\big)$
\EndFor
\State $\mathcal{P} \gets$ transitive closure of $\mathcal{P}$ with $\{(u,v): v\in M_u\}$;\quad $\rho$ from the $\rho_u$
\State \Return $\mathcal{P}$ and $\rho$
\end{algorithmic}
\end{algorithm}

\subsection{Privacy filter}
\label{sec:method-filter}

The privacy filter $\Phi$ is a key component of Blueprint. Its key function is to map real records and pairs to synthetic records and pairs of the same \textit{form}.
By the form of the data, we mean its attributes, formats and conventions and the ways in which duplicate records differ. 
Both design calls in Blueprint receive their inputs through the filter, which runs locally. We define it by its input, a rewriting step, a validation step and its output.

\emph{Input.} The input to $\Phi$ is any set of records of $R$, taken singly or as pairs, that is to be included in a design prompt.
Let $\mathrm{tok}(r)$ be the set of tokens in the attribute values of a record $r$, compared case-insensitively, and let $\mathrm{df}(t)$ be the number of records of $R$ that contain the token $t$. The \emph{identifying
tokens} of $r$ are those that are rare in the dataset,
\begin{equation}
\begin{aligned}
I(r)=\ &\{t\in\mathrm{tok}(r): t \text{ contains a digit and } \mathrm{df}(t)\le d_{\mathrm{num}}\}\\
\cup\ &\{t\in\mathrm{tok}(r): t \text{ is a word of at least three letters and } \mathrm{df}(t)\le d_{\mathrm{word}}\},
\end{aligned}
\label{eq:identifying}
\end{equation}
where $d_{\mathrm{num}}$ and $d_{\mathrm{word}}$ are thresholds on the number of records. An attribute value that contains an identifying token is termed an \emph{identifying value}.

\begin{figure}[pos=!t]
\centering
\resizebox{\textwidth}{!}{\input{figures/fig_filter_example}}
\caption{Illustration of the privacy filter applied on one pair of records taken from the synthetic patient benchmark. Below the organization boundary are two records
of one patient, registered by a hospital and by a clinic, that the record round merged. Above it is the pair shown as
the hosted model receives it. No name, date, identifier, address or zip code of the original appears, and the relations between the two records are preserved: the first name missing from one record is missing in its rewrite, the birth date appears in the same two
formats, the masked identifier keeps the suffix of the full one, and the zip code loses its leading digit in the same
record. From this pair and the remaining evidence, the hosted model generated key functions over dates, name tokens,
identifier suffixes with addresses and zip codes, and phonetic name signatures, which are applied to the real
records locally.}
\label{fig:filter-example}
\end{figure}
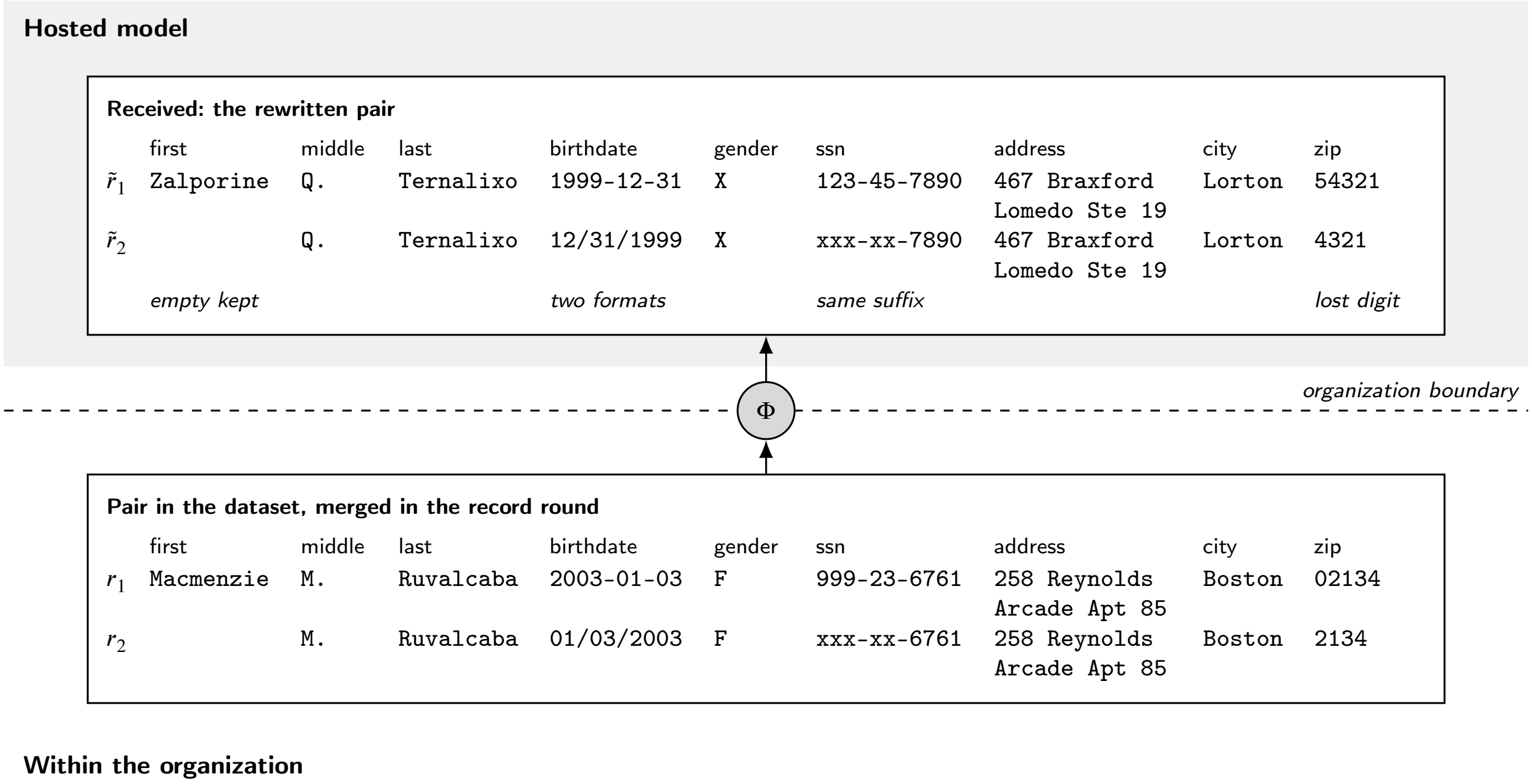

\emph{Rewriting.} The filter model maps each record $r$ to a synthetic record $\tilde r$ over the same
attributes. It is instructed to replace every name, code, identifier, number, date and address while preserving the form of each value: letters remain letters, digits remain digits, and punctuation, separators and capitalization are unchanged. Ordinary descriptive words, empty values and the entity type are also left in place. A pair $(r,r')$ is rewritten jointly under a consistency condition: a value shared
by the two records is replaced by the same synthetic value in both, and a value that differs between them is replaced by two synthetic values that differ in the same way, whether in word order, abbreviation, punctuation, an added suffix, a missing part or a number. The filter model is given $I(r)$ for every record it rewrites, so that the tokens that must be replaced are stated explicitly. Figure~\ref{fig:filter-example} shows a pair of the patient benchmark before and
after rewriting.

\emph{Validation.} The validator accepts a rewrite $\tilde r$ of $r$ if and only if
\begin{equation}
\mathrm{tok}(\tilde r)\cap I(r)=\emptyset \quad\text{and}\quad \tilde r[a]\neq r[a]\ \text{ for every } a\in A \text{ with } r[a]\neq\emptyset ,
\label{eq:valid}
\end{equation}
and accepts a rewritten pair if neither synthetic record contains an identifying token of either real record and
both satisfy the second condition. A rejected rewrite is returned to the filter model, together with the offending values, at most $\tau$ times. Thereafter, the validator replaces those values itself, character by character within the same character class. Any item that still fails Eq.~\eqref{eq:valid} is withheld.

\emph{Output.} For every input item that was not withheld, the filter outputs a synthetic record or pair with the same attributes, the same form of every value, the same entity type and, for a pair, the same differences between its two records. It also outputs a log of every item rewritten, retried, replaced or withheld, from which the disclosed content and the number of filter calls can be audited (Section~\ref{sec:results-privacy}, Table~\ref{tab:exposure-full}).

\emph{Threat model and guarantee.} We design the filter against one adversary: the operator of the hosted model,
who observes every design prompt but holds no copy of the dataset. Because only accepted items are transmitted, Eq.~\eqref{eq:valid} holds for \textit{every} (not merely, on average) item that this adversary receives: no identifying token of the record it rewrites appears in it, and no non-empty attribute value of that record appears unchanged. Apart from words of fewer than three
letters, any remaining original token therefore occurs in more than $d_{\mathrm{word}}$ records (or more than $d_{\mathrm{num}}$ if it contains a digit) and does not by itself distinguish a record. This guarantee is syntactic. It does not bound what may be inferred from the form of the values, from the ordinary words left in place, or from
a synthetic value that resembles the one it replaces. Nor does Eq.~\eqref{eq:valid} compare a rewrite with the other records of the dataset, so a synthetic value can coincide with a rare value of another record; Section~\ref{sec:results-privacy} measures how often this happened. The filter thus provides pseudonymization under an enforced rule rather than differential privacy. It applies only to the design calls, since the execution calls are assumed to run within the organization (Section~\ref{sec:discussion}).

\subsection{Identity rules}
\label{sec:method-theory}

Deciding whether two records denote the same entity requires knowledge about their entity type. This knowledge can be stated once per dataset rather than inferred anew in every matching decision, so the first design call specifies it before any matching takes place.

\emph{Definition.} The identity rules of a dataset consist of a triple $(K,\kappa,\iota)$: a finite set of entity types $K$, a classifier $\kappa$ that maps any record over $A$ to $K\cup\{\text{other}\}$, and, for every type $k\in K\cup\{\text{other}\}$, a card $\iota(k)$. A type is a category of entity within the dataset, such as a watch or a printer cartridge among product offers. A card is a text of at most $\ell$ words consisting of four parts (Appendix~\ref{app:cards} reproduces two cards). \textsc{Identifies} states what determines the identity of an entity of that type. \textsc{Harmless}
lists the differences between records that do not change identity. \textsc{Variant} lists the attributes whose difference indicates a different entity. \textsc{Same means} states in one sentence what ``same'' means for the type at
the level of identity the dataset uses. The rules are obtained from the hosted model in one design call,
\begin{equation}
(K,\kappa,\iota)=\textsc{DesignRules}\big(A,\ \Phi(S),\ \Phi(N)\big),
\label{eq:designrules}
\end{equation}
where $A$ is accompanied by a one-line description of what a record represents, $S$ is a random sample of $n_s$ records, and
$N$ is a random sample of $n_p$ pairs, each a record with its top-ranked neighbor under the record-round blocker.
The pairs are unlabeled: the hosted model is informed only that most of them are probable duplicates and is instructed to note the differences within each pair. Pairs are included because the variation between duplicates is observable only in pairs. A
sample of records shows which attributes identify an entity, but not which variations occur within a single entity. We require the classifier to be a deterministic function of the attribute values, so that every record is assigned a type before matching begins and the assignment can be inspected.

\emph{Role in matching.} The card $\iota(\kappa(t))$ is an explicit input to every matching decision about a target $t$ and is the only dataset-specific instruction that the local model receives. The matching
criterion is therefore fixed before any decision is made, is the same for every record of a type, and can be inspected and corrected by the organization that holds the data. None of these properties holds for a criterion that remains implicit in a model's judgment. 

\subsection{The record round}
\label{sec:method-anchored}

The record round resolves the duplicates that a conventional blocker already brings together. Its decisions also serve as the evidence from which the blocking keys are later designed.

\emph{Definition.} Let $B_0$ be a blocker that assigns every record $r$ a list $B_0(r)$ of at most $c-1$
candidate records, ranked by the blocker's score and possibly empty. The record round makes one \emph{anchored
decision} per record with a non-empty list,
\begin{equation}
(M_r,\rho_r)=\textsc{Resolve}\big(r;\ B_0(r);\ \iota(\kappa(r))\big),
\label{eq:resolve}
\end{equation}
in which the local model returns two outputs: the subset $M_r\subseteq B_0(r)$ of candidates that it identifies as denoting the same entity as the \emph{target} $r$, and a \emph{representative} $\rho_r$ of $\{r\}\cup M_r$. The representative is a merged record in the sense of \citet{benjelloun2009swoosh}, for which the model is instructed to take the most complete correct value of every attribute among those records. The model may select only candidates in the list, and it decides according to the card of the target's type and a fixed set of generic rules shared by all datasets. The generic rules follow three principles: variation in surface form does not
change identity, whereas a differing qualifier such as an edition, a size or a version does; agreement on a rare
value is stronger evidence than agreement on a common one; and an uncertain candidate is not selected. Where the
card and the generic rules conflict, the card takes precedence. Two records are merged when either selects the other. The partition after the round is the transitive closure of the merged pairs, and every cluster $C$ in it carries a representative $\rho(C)$.

\emph{Terminology.} In the blocking literature a \textit{blocking key} maps a record to a key value, the records that share
a value form a \textit{block}, and the pairs inside a block (formed by pairing all the records within that block) are the \textit{candidate pairs}. An anchored decision instead compares a single target with its candidate list. For brevity, we also refer to a target together with its list as a \emph{block}. Such blocks could overlap, because each record is a target once but may be a candidate in many other lists.

\emph{Properties.} An anchored decision differs from a pairwise decision and from a set-partition decision in two
respects. First, its cost is at most one model call per record, independent of the number of candidate pairs, so the record round makes at most $n$ calls. Second, its effect is bounded: a single call can merge the target only with the candidates that it selects. The rule against selecting an uncertain
candidate reflects an asymmetry of errors in the method: a merge is never undone, whereas a missed match can still be recovered in the entity round. The blocker is a parameter of the method: any candidate generator that uses no language model and places most true pairs in a candidate list is admissible (Section~\ref{sec:setup} describes the blocker used in this study). Blueprint's record round extends the selection prompt of \citet{wang2025match} with the card and the representative.

\subsection{Designed blocking keys}
\label{sec:method-keys}

Candidate generation can be designed from evidence rather than configured in advance, and the record round provides that evidence.

\emph{Definition.} A \emph{blocking key function} maps a record to a set of key strings, as in token blocking, and
two records are candidates for each other when they share a string. The second design call returns a small set $F$
of such functions,
\begin{equation}
F=\textsc{DesignKeys}\big(A,\ \Phi(E)\big),
\label{eq:designkeys}
\end{equation}
where the evidence $E$ is drawn from the record round and has three parts: (i) the most divergent pair of members from each of a sample of merged clusters, labeled only by the attributes on which the two records differ; (ii) a sample of pairs that the round kept apart; and (iii) $n_r$ random records. The merged pairs reveal which variations occur within an entity and must therefore be tolerated by a key, whereas the pairs kept apart reveal which similarities do not indicate identity. We impose three conditions on the design. First, the objective is recall alone, since precision is the responsibility of the local model, which is instructed to reject candidates that are not duplicates. Second, each function must be a general rule over the
attributes, not a list of values taken from the evidence. Third, no key string may be shared by more than about 500 records (Appendix~\ref{app:prompt-keys}).

\emph{Properties.} Because the functions are defined over attributes and formats rather than over values, keys designed
from rewritten data apply unchanged to the real records, on which they are computed locally. Unlike a key chosen before resolution, the designed keys are derived from the local model's own decisions on the dataset at hand. Unlike learned blocking schemes, they are not restricted to a predefined space of predicates.

\subsection{The entity round}
\label{sec:method-entity}

Decisions made one record at a time can leave an entity split across several clusters. Each fragment, however, carries more information than any one of its records. The entity round therefore repeats the anchored decision over the resolved entities, with candidates generated by the designed keys rather than by the blocker.

\emph{Definition.} Let $U$ be the partition after the record round. Its clusters are the \emph{units} of the entity
round, each unit $u\in U$ being represented by $\rho(u)$. Let \mbox{$\mathrm{keys}(u)=\bigcup_{f\in F}f(\rho(u))$}. A key string is \emph{selective} if at most $s$ units hold
it. The candidate list $L_u$ of a unit $u$ consists of the units that share a selective key string with $u$, ranked
by the number of shared strings and then by the score of the record-round blocker, and truncated to $c-1$ units. The entity round makes one anchored decision per unit with a non-empty list,
\begin{equation}
(M_u,\rho_u)=\textsc{Resolve}\big(\rho(u);\ \rho(L_u);\ \iota(\kappa(\rho(u)))\big),
\label{eq:resolve-entity}
\end{equation}
under the merge rule of the record round. The final partition is the transitive closure of the merges from both rounds, with updated representatives. We use a single entity round (Section~\ref{sec:results-ablation} reports the effect of adding a second). The representatives are computed and compared locally and never enter a design prompt.

\emph{Properties.} The entity round differs from the record round only in its inputs, in two respects whose effects Section~\ref{sec:results-rounds} measures separately. First, its candidates are generated by keys designed for the dataset rather than by lexical retrieval, so they can include pairs whose records share no words, such as a translated title or an offer that provides only a product code. Second, because its units are entities rather than records, a representative can combine a brand from one record with a model code from another, so that a pair rejected by a record-level decision can become decidable. The selectivity condition bounds the influence of a coarse key: a string held by more than $s$ units (such as a common word or the name of a language) generates no candidates, and every list has at most $c-1$ members regardless of the keys. The entity round makes at most one call per unit, hence at most $n$ calls, so the method as a whole makes at most $2n$ execution calls and two design calls. The number of calls is therefore linear in the number of records and independent of the number of candidate pairs. An entity-round call is, however, longer than a record-round call, because its items are merged records.

\emph{Alternative design.} An alternative design groups the units into key blocks and instructs the local model to partition each block in a single call (Section~\ref{sec:results-ablation} compares the two designs). A key block assembled by a coarse key can contain dozens of unrelated units. Because each unit is a cluster, a single partition response that groups such units together creates every pair between their members at once. The anchored
decision avoids this failure mode: the expected response to a list of unrelated candidates is the empty set, and no response can merge more than the target with the candidates it selects. 

%% file: figures/fig_approach.tex
\color{black}%
\begin{tikzpicture}[x=1cm,y=1cm,font=\sffamily\footnotesize,
  proc/.style={draw,semithick,fill=white,align=center,inner sep=5pt,minimum height=1.25cm},
  store/.style={draw,semithick,fill=white,align=center,inner sep=4pt,minimum height=0.9cm},
  filt/.style={draw,semithick,fill=black!15,circle,inner sep=1pt,minimum size=0.64cm},
  flow/.style={-{Latex[length=2mm,width=1.6mm]},semithick},
  lab/.style={font=\sffamily\scriptsize,inner sep=1.5pt,fill=white},
  stepno/.style={circle,fill=black,text=white,inner sep=0.6pt,minimum size=0.42cm,font=\sffamily\scriptsize\bfseries}]
\fill[black!6] (-0.35,3.05) rectangle (16.75,5.6);
\draw[dashed,semithick] (-0.35,2.55) -- (16.75,2.55);
\node[anchor=west,font=\sffamily\footnotesize\bfseries] at (-0.25,5.3) {Hosted model};
\node[anchor=west,font=\sffamily\scriptsize] at (-0.25,4.95) {outside the organization};
\node[anchor=west,font=\sffamily\scriptsize] at (-0.25,4.65) {two calls per dataset};
\node[anchor=west,font=\sffamily\footnotesize\bfseries] at (-0.25,-1.75) {Within the organization};
\node[anchor=west,font=\sffamily\scriptsize] at (3.25,-1.75) {real records, the local model and the privacy filter $\Phi$};
\node[anchor=east,font=\sffamily\scriptsize\itshape] at (16.75,2.76) {organization boundary};
\node[proc,minimum width=3.7cm] (rules) at (4.6,4.2) {\textsc{DesignRules}\\[1pt] identity rules $(K,\kappa,\iota)$};
\node[proc,minimum width=3.3cm] (keys) at (11.9,4.2) {\textsc{DesignKeys}\\[1pt] key functions $F$};
\node[stepno] at (rules.north west) {0};
\node[stepno] at (keys.north west) {2};
\node[filt] (phi1) at (3.3,2.55) {$\Phi$};
\node[filt] (phi2) at (10.7,2.55) {$\Phi$};
\node[store] (R) at (0.6,0.5) {dataset\\$R$};
\node[proc] (rr) at (4.6,0.5) {\textbf{Record round}\\[1pt] $\textsc{Resolve}\big(r;\,B_0(r);\,\iota(\kappa(r))\big)$\\[1pt] {\scriptsize every record $r$; at most $n$ calls}};
\node[store] (P) at (8.05,0.5) {$\mathcal{P},\ \rho$};
\node[proc] (er) at (11.9,0.5) {\textbf{Entity round}\\[1pt] $\textsc{Resolve}\big(\rho(u);\,\rho(L_u);\,\iota(\kappa(\rho(u)))\big)$\\[1pt] {\scriptsize every unit $u$; at most $n$ calls}};
\node[store] (out) at (15.95,0.5) {entities\\$\mathcal{P},\ \rho$};
\node[store,minimum height=0.6cm] (b0) at (4.6,-1.0) {blocker $B_0$};
\node[stepno] at (rr.north west) {1};
\node[stepno] at (er.north west) {3};
\draw[flow] (R) -- (rr);
\draw[flow] (rr) -- (P);
\draw[flow] (P) -- (er);
\draw[flow] (er) -- (out);
\draw[flow] (b0) -- (rr);
\draw[flow] (R.north) |- (1.9,1.85) -| (phi1.south);
\node[lab] at (1.9,1.85) {samples $S$, $N$};
\draw[flow] (phi1.north) -- (phi1.north |- rules.south) node[lab,pos=0.42,right=2pt] {$\Phi(S),\,\Phi(N)$};
\draw[flow] (5.75,0 |- rules.south) -- (5.75,0 |- rr.north) node[lab,pos=0.72,right=2pt] {$(K,\kappa,\iota)$};
\draw[flow] (P.north) |- (9.4,1.85) -| (phi2.south);
\node[lab] at (9.4,1.85) {evidence $E$};
\draw[flow] (phi2.north) -- (phi2.north |- keys.south) node[lab,pos=0.42,right=2pt] {$\Phi(E)$};
\draw[flow] (12.9,0 |- keys.south) -- (12.9,0 |- er.north) node[lab,pos=0.72,right=2pt] {$F$};
\end{tikzpicture}

%% file: figures/fig_filter_example.tex
\color{black}%
\begin{tikzpicture}[x=1cm,y=1cm,font=\sffamily\footnotesize,
  box/.style={draw,semithick,fill=white,inner sep=6pt},
  filt/.style={draw,semithick,fill=black!15,circle,inner sep=1pt,minimum size=0.64cm},
  flow/.style={-{Latex[length=2mm,width=1.6mm]},semithick}]
\newcommand{\hd}[1]{{\sffamily\scriptsize #1}}
\newcommand{\vl}[1]{{\ttfamily\footnotesize #1}}
\newcommand{\nt}[1]{{\sffamily\scriptsize\itshape #1}}
\newcommand{\rectab}[1]{{\setlength{\tabcolsep}{3.5pt}%
  \begin{tabular}{@{}l@{\hspace{7pt}}p{1.45cm}p{0.85cm}p{1.45cm}p{1.6cm}p{0.9cm}p{1.75cm}>{\raggedright\arraybackslash}p{2.1cm}p{1.0cm}p{1.25cm}@{}}#1\end{tabular}}}
\fill[black!6] (-0.35,3.45) rectangle (16.75,7.55);
\draw[dashed,semithick] (-0.35,2.95) -- (16.75,2.95);
\node[anchor=west,font=\sffamily\footnotesize\bfseries] at (-0.25,7.25) {Hosted model};
\node[anchor=west,font=\sffamily\footnotesize\bfseries] at (-0.25,-1.05) {Within the organization};
\node[anchor=east,font=\sffamily\scriptsize\itshape] at (16.75,3.16) {organization boundary};
\node[box] (sent) at (8.2,5.25) {\rectab{%
  \multicolumn{10}{@{}l}{\sffamily\scriptsize\bfseries Received: the rewritten pair}\\[3pt]
   & \hd{first} & \hd{middle} & \hd{last} & \hd{birthdate} & \hd{gender} & \hd{ssn} & \hd{address} & \hd{city} & \hd{zip}\\[1pt]
  $\tilde r_1$ & \vl{Zalporine} & \vl{Q.} & \vl{Ternalixo} & \vl{1999-12-31} & \vl{X} & \vl{123-45-7890} & \vl{467 Braxford Lomedo Ste 19} & \vl{Lorton} & \vl{54321}\\[1pt]
  $\tilde r_2$ &  & \vl{Q.} & \vl{Ternalixo} & \vl{12/31/1999} & \vl{X} & \vl{xxx-xx-7890} & \vl{467 Braxford Lomedo Ste 19} & \vl{Lorton} & \vl{4321}\\[3pt]
   & \nt{empty kept} &  &  & \nt{two formats} &  & \nt{same suffix} &  &  & \nt{lost digit}}};
\node[box] (real) at (8.2,0.95) {\rectab{%
  \multicolumn{10}{@{}l}{\sffamily\scriptsize\bfseries Pair in the dataset, merged in the record round}\\[3pt]
   & \hd{first} & \hd{middle} & \hd{last} & \hd{birthdate} & \hd{gender} & \hd{ssn} & \hd{address} & \hd{city} & \hd{zip}\\[1pt]
  $r_1$ & \vl{Macmenzie} & \vl{M.} & \vl{Ruvalcaba} & \vl{2003-01-03} & \vl{F} & \vl{999-23-6761} & \vl{258 Reynolds Arcade Apt 85} & \vl{Boston} & \vl{02134}\\[1pt]
  $r_2$ &  & \vl{M.} & \vl{Ruvalcaba} & \vl{01/03/2003} & \vl{F} & \vl{xxx-xx-6761} & \vl{258 Reynolds Arcade Apt 85} & \vl{Boston} & \vl{2134}}};
\node[filt] (phi) at (8.2,2.95) {$\Phi$};
\draw[flow] (real.north) -- (phi.south);
\draw[flow] (phi.north) -- (sent.south);
\end{tikzpicture}

%% file: sections/benchmark.tex
\section{A patient-linkage benchmark}
\label{sec:benchmark}

Blueprint is designed for datasets that may not be sent to a hosted model, of which patient records are the motivating case. We found no public dataset suitable for this evaluation: the generators reviewed in Section~\ref{sec:related-testdata} leave error rates to the user, the population simulators produce no patient registrations, and the studies that measure errors in real registrations do not release their records. This section presents the benchmark that we built to fill this gap. It is the third contribution of the paper and one of the six datasets evaluated in Section~\ref{sec:results}.

\subsection{Requirements}

A benchmark for this setting should provide a linkage method with the information that it would have in practice, and no more. Four requirements follow from this principle.
\begin{enumerate}
\item[R1] \emph{Registrations.} A record is a registration: the data that one organization recorded about a patient at the time of a visit, limited to the attributes that the organization collects. A marriage, a move or a nickname therefore
  appears in some records of a patient and not in others.
\item[R2] \emph{Demographics only.} A linkage method receives demographic attributes and nothing clinical: first, middle and last name, birth date, gender, Social Security number (SSN), address, city and zip code.
\item[R3] \emph{Measured error rates.} Errors occur at rates calibrated to measurements on real patient data.
\item[R4] \emph{Exact gold standard.} The identity behind every record is known, so that every error a method makes
  can be traced to its cause.
\end{enumerate}

\subsection{Generative model}

We generate the benchmark from Synthea \citep{walonoski2018synthea}, an open simulator of synthetic patients with dated life histories, which we use unchanged. A single run with one seed produces a population of 57,412 Massachusetts patients with 9.4 million dated encounters at 1,216 organizations. From these histories, we generate the records with a three-layer model. Let $x_p(t)$ denote the true demographic attributes of a patient $p$ at date $t$, let
$\pi_s$ denote the profile of a source $s$, that is, which attributes it collects and in what form, and let
$\varepsilon$ denote clerical error. The registration of $p$ at $s$ on date $t$ is the record
\begin{equation}
r=\varepsilon\big(\pi_s(x_p(t))\big),
\label{eq:registration}
\end{equation}
so that two records of one patient can differ because the patient changed between two dates, because two sources
record differently, or because of a clerical error. Only the demographic attributes of R2 are given to a linkage method. The simulator's clinical attributes are not used.

\emph{Person and time.} The state $x_p(t)$ follows the simulated life history. The maiden surname is used before the
simulated date of marriage and the married surname after it. Residential moves occur at the measured annual rate from the age of 18 \citep{census2022mobility}. Each new address is taken from another simulated patient. Some patients have a nickname or an anglicized first name, which certain sources record in place of the given name.

\emph{Sources.} Each organization that a patient visited contributes one record, generated at the first visit from the patient's state on that date (R1). The profile $\pi_s$ determines how the source records the SSN (in full, as its last four digits or not at all) and how often it leaves it blank. It also determines how the middle name is recorded (in full, as an initial or not at all), the date format, whether accents are retained and how Hispanic double surnames are written.
These profiles follow multisite studies of the attributes available for patient matching
\citep{culbertson2017building,deng2023evolving}. Four types of secondary source hold only a subset of the attributes: a state registry, a reference laboratory that records only initials, birth year and zip code, a pharmacy, and a claims extract.

\emph{Clerical error.} Blank values, placeholder values, typing errors, transposed digits, swapped name fields and
placeholder names for newborns are introduced at per-record rates (R3), which
Section~\ref{sec:benchmark-calibration} relates to the measurements of \citet{just2016patient} and
\citet{joffe2014benchmark}.

Two further mechanisms act on the population rather than on individual records. \emph{Similar but distinct patients} are
introduced as hard negatives: siblings at the same address, twins who share a birth date and an address
\citep{horon2022twins}, a parent with the same name as a child, unrelated patients with the same name and birth date
\citep{mccoy2013matching,zech2016measuring}, shared placeholder SSNs, and records that carry another patient's
address or birth date. \emph{Repeat registrations} create a second record of a patient at the same source years later, under a new identifier, as occurs within a single master patient index \citep{joffe2014benchmark,onc2014patient}.

We match the density of duplicates to that of the other datasets with a single rule: the source that a patient visits most often always retains the patient's record, and every other source retains it with probability 0.01. Most patients therefore have a single record, as in Songs and Citations (Table~\ref{tab:datasets}). The gold standard is the simulator's patient identity (R4). The generator also logs the provenance of every change that it makes to a record.

\subsection{Calibration}
\label{sec:benchmark-calibration}

We set the rate parameters of the generator from published measurements. The principal reference measurements are the per-attribute discrepancies that \citet{just2016patient} measured on 398,939 confirmed duplicate pairs from master patient indexes in ten states. The others are the availability of the SSN and of its last four digits by site
\citep{culbertson2017building,deng2023evolving}, the rates of missing and placeholder values
\citep{joffe2014benchmark}, the twin birth rate \citep{horon2022twins}, the annual mover rate
\citep{census2022mobility}, the share of people who share a name and a birth date
\citep{mccoy2013matching,zech2016measuring}, and the duplicate rate within one index
\citep{joffe2014benchmark,onc2014patient}. The datasheet released with the benchmark lists every parameter with its reference measurement. Per-record rates are set so that the generated true pairs reproduce the measured per-pair rates
(Table~\ref{tab:calibration}). Five of the six rates fall within 0.03 of the measurement. The middle-name rate is lower by 0.11 because the per-record rates were calibrated at a higher duplicate density, at which this rate is 0.60. As in the measurement, SSN disagreement is mostly a blank
value or a shared placeholder, a wrong birth date is rare, and a missing middle name is common. We set the parameters that govern namesakes, moves, siblings and same-name parents at the upper end of their measured ranges, so that the benchmark errs toward being harder rather than easier.

\begin{table}[tbp]
\caption{Share of true pairs whose two records disagree on each attribute, as measured on real duplicate pairs \citep{just2016patient} and in the benchmark. The benchmark rate is computed over the true pairs in which both records contain the attribute.}
\label{tab:calibration}
\small
\centering
\renewcommand{\arraystretch}{1.15}
\begin{tabular}{@{}lrrr@{}}
\toprule
\textbf{Attribute} & \textbf{Measured} & \textbf{Benchmark} & \textbf{Difference} \\
\midrule
First name & 0.226 & 0.197 & $-0.029$ \\
Middle name & 0.580 & 0.469 & $-0.111$ \\
Last name & 0.237 & 0.258 & $+0.021$ \\
Birth date & 0.062 & 0.068 & $+0.006$ \\
Gender & 0.060 & 0.057 & $-0.003$ \\
SSN & 0.530 & 0.515 & $-0.015$ \\
\bottomrule
\end{tabular}
\end{table}

\subsection{The released dataset}

We fixed the dataset before running any experiment. Its patients are the first 39,000 simulated patients and 7,804 similar but distinct patients added as hard negatives (3,895 siblings, 1,232 twins, 1,903 namesakes and 774 same-name parents). Of these 46,804 patients, 45,305 receive at least one of the 50,043 records, and 4,534 receive two or more. These yield 4,949 true pairs, and the largest cluster has four records. The additional copies make up 9.5\% of the records, a density between those of Songs and Citations. Most records come from hospitals and clinics, and the rest from the secondary
sources. Of the 46,804 patients, 3,880 share a name and a birth date with another patient. All but 74 of them belong to the 1,903 namesake pairs added by construction. Figure~\ref{fig:filter-example} shows one true pair: a hospital record and a clinic record of the same patient. The release also includes the gold clusters, the provenance of every change, the datasheet of parameters and reference measurements, and the generator with its documentation, so that the benchmark can be regenerated from its seed or rebuilt with other settings.

The benchmark is synthetic throughout, so its difficulty is the result of design. Each rate parameter is tied to a measurement and reported against it, but the nickname table, the construction of households and the attribute sets of the sources are design choices informed by measurements rather than measured end to end (Section~\ref{sec:discussion}).

%% file: sections/setup.tex
\section{Experimental setup}
\label{sec:setup}

The experiments address three questions. The first is how Blueprint compares with prior LLM-based
methods in accuracy and in cost, when all of them run on the same local model. The second is what evidence the
identity rules require: individual records or near-duplicate pairs, real or rewritten. The third is what the
privacy filter costs in accuracy, and what the hosted model receives.

\subsection{Datasets}

We benchmark Blueprint using six datasets. Three are public benchmarks with a prior blocking literature on the same data. The other three were built for this study: a synthetic patient dataset, which is the privacy-bound case that motivates the method, and two product datasets drawn from the Web Data Commons (WDC) product corpus that share no test product with the WDC benchmark.
The datasets hold 10,000 to 51,301 records. The three larger ones match the largest dataset on which we found a prior study using a language model for matching or clustering: the 50,000-record scalability test of \citet{fu2025llmcer}, whose main experiments extend only to 19,375 records. Table~\ref{tab:datasets} summarizes the datasets, Section~\ref{sec:benchmark} presents the patient benchmark, and Appendix~\ref{app:datasets} describes the construction of the two new WDC datasets.

\begin{table}[tbp]
\caption{The six benchmark datasets at the scale evaluated. True pairs are counted after transitive closure of the
labeled links, so an entity of $n$ records contributes $\binom{n}{2}$ pairs. All datasets are resolved as a single table. Those that arrive as two tables are stacked with a hidden source attribute, because their gold standards label duplicates within a table as well as across tables. }
\label{tab:datasets}
\footnotesize
\setlength{\tabcolsep}{3pt}
\renewcommand{\arraystretch}{1.12}
\begin{tabular}{@{}>{\raggedright\arraybackslash}p{1.45cm}>{\raggedright\arraybackslash}p{4.7cm}>{\raggedleft\arraybackslash}p{1.0cm}>{\raggedright\arraybackslash}p{1.9cm}>{\raggedright\arraybackslash}p{2.7cm}>{\raggedright\arraybackslash}p{3.6cm}@{}}
\toprule
Dataset & Source & Records & Entities with $\geq$2 records / true pairs & Gold standard; scored on & Sources of difficulty \\
\midrule
\textbf{WDC} & Product offers from web shops: the WDC Block benchmark, official small split \citep{brinkmann2024scblock,peeters2023wdcmulti} & 10,000 & 4,703 / 11,681 & Shop-published product identifiers (GTIN/MPN); the official 4,500 labeled test pairs, 500 positive & Blank brand in most offers; rewritten or translated titles; variants that differ by one token \\
\rowcolor{black!6} \textbf{WDC-Four-Domains} & The four hand-labeled category test sets of the WDC product corpus v2 (computers, cameras, watches, shoes) \citep{primpeli2019wdc}, each product with its offers from the corpus & 10,000 & 1,608 / 25,345 & Corpus identifier clusters; the 4,376 human-verified pairs, 1,198 positive & Four identity conventions in one dataset, from reference numbers to size and color variants; look-alike siblings \\
\textbf{WDC-Multi} & Four further categories of the same corpus (clothing, home and garden, sports, automotive); half the duplicated products listed in two or more languages; every singleton the nearest other product of a duplicated one & 10,000 & 2,466 / 21,678 & Corpus identifier clusters; all pairs & Copies that share no words, a quarter of records not in English; sibling products as distractors \\
\rowcolor{black!6} \textbf{Citations} & CiteSeer and DBLP bibliographic records, as packaged with the Magellan benchmarks \citep{konda2016magellan,wang2024uniblocker} & 51,301 & 45,000 entities in all / 9,969 & CiteSeer--DBLP links, closed transitively; all pairs & Truncated titles, abbreviated authors, missing venue and year in the auto-extracted source \\
\textbf{Songs} & Million Song Dataset \citep{bertin2011million}, as packaged for blocking research \citep{thirumuruganathan2021design,paulsen2023sparkly} & 50,000 & 45,843 entities in all / 7,087 & Echo Nest duplicate list, closed transitively; all pairs & Same title on nearly every true pair, with different releases and durations; live and remix versions that are distinct \\
\rowcolor{black!6} \textbf{Patients} & Synthetic patient registrations from Synthea life histories \citep{walonoski2018synthea}: one record per source a patient visited, thinned so that most patients have one record; clerical errors at rates calibrated to a real linkage study \citep{just2016patient}, moves, name changes, twins & 50,043 & 4,534 / 4,949 & The generator's patient identity, exact; all pairs & Demographics only; SSN often masked or missing; namesakes and twins; additional copies make up 9.5\% of the records, between Songs and Citations \\
\bottomrule
\end{tabular}
\end{table}

The Songs and Citations samples are entity-level: entities are sampled and every record of a sampled entity is retained, ensuring preservation of the duplicate structure. The two new product datasets retain every offer of a product that has copies, up to a cap of twelve, and one offer of every singleton product, such that the identifier-based gold standard has no unlabeled duplicates. The gold standard of Patients is exact by construction. WDC-Four-Domains is the only one of the six datasets with human-verified test pairs. Neither new dataset overlaps the WDC benchmark: WDC-Four-Domains shares no test product with it, and WDC-Multi shares no product at all. The attributes shown to the local model are title, brand, price and the first 200 characters of
the description for the three product datasets; title, release, artist, duration and year for Songs; title,
authors, journal and year for Citations; and first, middle and last name, birth date, gender, SSN, address,
city and zip code for Patients.

\subsection{Record-round blocker}

Candidates for Blueprint's record round and for the two baselines that accept external candidates come from the same retrieval: each record retrieves its $k$ nearest neighbors using BM25 score \citep{robertson2009probabilistic} over the attributes and tokens listed
in Table~\ref{tab:settings}. These two baselines decide every pair formed by a record and one of its nearest neighbors. The
record round forms a candidate list for each record from its neighbors in both directions (the records it retrieved, followed by the records that retrieved it), ranked by score and truncated to $c-1=59$. A record receives no list, and therefore no call, if none of its $k$ neighbors also lists it among its own neighbors (that is, if it has no mutual neighbor). Table~\ref{tab:reach} (Section~\ref{sec:results-rounds}) reports the share of true pairs that each
candidate set covers.

\subsection{Compared methods}

We compare three prior LLM-based methods, one for each way of presenting records to a model, and run each with both local models.

\emph{Select prompt} \citep{wang2025match}. The local model is called once per record. It receives the record with its ranked candidates and names those that denote the same entity. Its selections are then closed transitively into clusters. It compares each record with its nearest neighbors under the same generic rules as Blueprint's record round. It differs from that round only in the absence of the card and the representative, and in its candidate lists, which are not truncated and are given to every record, whether or not it has a mutual neighbor. It is therefore the most direct baseline. Its original paper uses Sparkly's top-10 BM25 candidates \citep{paulsen2023sparkly}, which come from the same family of candidate generator.

\emph{Batched pairwise prompt} \citep{fan2024batcher}. Each call presents ten candidate pairs and returns a binary decision for each. The decisions are then closed transitively. We run it zero-shot on the same nearest-neighbor pairs, without the demonstration
selection of the original, since no labels are assumed. Its original paper takes candidate pairs from the Magellan
benchmarks and places blocking outside its scope.

\emph{LLM-CER} \citep{fu2025llmcer}. We run the closest prior system end to end with its published implementation. LLM-CER generates candidates with its own blocker (MiniLM sentence embeddings with locality-sensitive hashing; \citealp{reimers2019sentence}), clusters sets of nine records per call, repeats any call whose response is inconsistent, and merges clusters hierarchically over the records nearest each cluster's centroid until a round merges nothing, for at most twenty rounds. Because its blocker is part of the method, it does not use the shared candidates described above. Three adaptations affect its behavior. First, its calls were directed to the two local models used in this study, in a different order from the original. Second, a call that failed or timed out was treated as an empty response, so that it could not halt a run. This happened to between 0 and 10 calls per run, most of them refused by the service's content filter. Third, we used its default block threshold of $0.70$ in place of the dynamic threshold described by \citet{fu2025llmcer}, because the dynamic threshold produced a single block of 6,985 records on which clustering did not terminate. On Patients, the default placed 38,162 of the 50,043 records in one block, so we raised the threshold to $0.80$, the smallest value that yielded workable blocks.

\emph{Blueprint.} Blueprint is run as described in Section~\ref{sec:method}: the identity rules, the record
round, the designed keys and one entity round, with the privacy filter on both design calls. The one exception is the selectivity condition, which the recorded runs omit and whose effect Section~\ref{sec:results-ablation} measures on the recorded responses. A further experiment varies only the card given to the open-weight local model (Section~\ref{sec:results-card}): no card, a card generated from real records, a card generated from rewritten records, and Blueprint's own card, generated from rewritten records and rewritten pairs. The decision without a card is repeated with the closed model on the same blocks. On Songs, the closed model's record round is also run with no card and with the card generated from real records.

\emph{Methods not compared.} We exclude three families of methods. The one-pair-per-call prompt \citep{peeters2025entity} is represented by the batched prompt; the two differ only in how pairs are packed into calls, and the cost of the former grows with the number of candidate pairs. The classical label-free matchers ZeroER \citep{wu2020zeroer} and AutoFJ
\citep{li2021autofj} are designed for two tables with aligned structured attributes, not for free-text offers.
Supervised matchers such as Ditto \citep{li2020deepentity} require labeled pairs, so we quote only the published result of the supervised SC-Block$+$Ditto pipeline on WDC as a reference \citep{brinkmann2024scblock}.

\subsection{Models}
\label{sec:setup-models}

We run every LLM-based method with two local models, so that each comparison isolates the method from the
model. The first is gpt-oss-120b, an open-weight model released under the Apache 2.0 license that an organization can run on a single server, although in these experiments it was accessed through a hosted deployment standing in for a local one (Section~\ref{sec:discussion}). With it, every call to the local model can remain within the organization, and the configuration
satisfies the constraint of Section~\ref{sec:method-setting}. The second is GPT-5-nano, a closed model that is itself a hosted service, so with it only the design calls are kept free of real records. We include it to show that the results do not depend on one local model. Both are run at their low reasoning setting. The hosted model is GPT-5.6 Sol. It is called once for the identity rules of each dataset, at medium reasoning, and once for the keys of each run, at the service's default reasoning setting. The identity-rules call is shared by the runs with the two local models because the rules do not depend on the local model. The filter model is gpt-oss-120b at low reasoning. The list prices per million input and output tokens are \$0.15 and \$0.60 for
gpt-oss-120b, \$0.05 and \$0.40 for GPT-5-nano, and \$5.50 and \$33.00 for GPT-5.6 Sol. All three models were accessed through one OpenAI-compatible interface, under the deployment names gpt-oss-120b, gpt-5-nano and gpt-5.6-sol, which carry no dated snapshot identifier. The calls of the reported runs were made between September 10 and October 21, 2026. A response that could not be parsed was treated as an empty decision. Such responses made up at most 0.7\% of Blueprint's calls and at most 1.4\% of the batched prompt's calls in any run. For the select prompt, their number was not recorded.

\subsection{Settings}

Table~\ref{tab:settings} lists every parameter of the method with the value used in all runs. The blocker's
attributes, tokens and $k$ follow the prior blocking literature on each dataset. We fixed the selectivity threshold $s$ and the use of a single entity round after the recorded runs, on the basis of the second-round trial and of re-applying the selectivity condition to the recorded responses, both reported in Section~\ref{sec:results-ablation}. Every other value was fixed before the reported experiments, and no value was tuned to maximize a score.

\begin{table}[tbp]
\caption{Parameters of Blueprint and the values used in every run.}
\label{tab:settings}
\small
\setlength{\tabcolsep}{5pt}
\begin{tabular}{@{}>{\raggedright\arraybackslash}p{1.3cm}>{\raggedright\arraybackslash}p{4.2cm}>{\raggedright\arraybackslash}p{10.4cm}@{}}
\toprule
Symbol & Parameter & Value \\
\midrule
\rowcolor{black!8} \multicolumn{3}{@{}l}{\textbf{Models}} \\
 & hosted model & GPT-5.6 Sol, one identity-rules call per dataset (medium reasoning) and one key-design call per run (default reasoning setting) \\
 & local model & gpt-oss-120b or GPT-5-nano, low reasoning \\
  & filter model & gpt-oss-120b, low reasoning; records or pairs in small batches \\
\rowcolor{black!8} \multicolumn{3}{@{}l}{\textbf{Record-round blocker}} \\
$k$ & neighbors & 20 (product datasets), 10 (Songs, Citations, patients) \\
  & attributes & title, brand, description (product datasets); title, artist (Songs); all four attributes (Citations); first name, last name, birth date, address, zip (patients) \\
 & tokens & words (product datasets, Songs), character 3-grams (Citations, patients) \\
$c$ & block cap & 60 records \\
\rowcolor{black!8} \multicolumn{3}{@{}l}{\textbf{Identity rules}} \\
$n_s$ & sample records & 400 \\
$n_p$ & neighbor pairs & 100 rank-one pairs, drawn at random \\
$\ell$ & card length & at most 120 words \\
 & classifier & keyword and regular-expression rules over the attributes, returned as code \\
\rowcolor{black!8} \multicolumn{3}{@{}l}{\textbf{Key design}} \\
 & merged-pair evidence & most divergent pair per merged cluster, stratified by the differing attributes, at least 8 per stratum (69 to 1,061 pairs in the runs) \\
 & kept-apart pairs & 40 (20 most similar, 20 at random) \\
$n_r$ & random records & 200 \\
 & key functions & 3 to 4, as executable code \\
\rowcolor{black!8} \multicolumn{3}{@{}l}{\textbf{Entity round}} \\
$s$ & selectivity & a key string held by more than 50 units generates no candidates \\
 & list length & $c-1=59$ candidates \\
 & ranking & shared key strings, then the record-round blocker's score \\
 & rounds & 1 \\
\rowcolor{black!8} \multicolumn{3}{@{}l}{\textbf{Privacy filter}} \\
$d_{\mathrm{num}}$ & identifying tokens with a digit & those in at most 200 records \\
$d_{\mathrm{word}}$ & identifying words & those in at most 10 records \\
 & validity & no identifying token retained; every non-empty attribute value changed (Eq.~\eqref{eq:valid}) \\
$\tau$ & retries & 3, then replacement by the validator \\
\bottomrule
\end{tabular}
\end{table}

\subsection{Evaluation metrics}
\label{sec:setup-metrics}

Two records are predicted to match when they belong to the same output cluster. Over the set of evaluated pairs,
\begin{equation}
P=\frac{\mathrm{TP}}{\mathrm{TP}+\mathrm{FP}},\qquad R=\frac{\mathrm{TP}}{\mathrm{TP}+\mathrm{FN}},\qquad
F_1=\frac{2PR}{P+R},
\end{equation}
where TP are predicted pairs that are gold pairs, FP predicted pairs that are not, and FN gold pairs that were
not predicted. Songs, Citations, WDC-Multi and Patients are scored against all gold pairs after transitive closure. WDC is scored by the convention of the benchmark and of the published systems evaluated on it
\citep{brinkmann2024scblock}: precision, recall and $F_1$ on the official 4,500 labeled test pairs, with the same rule for a
predicted match. Its identifier-based gold standard labels offers with identical titles as distinct products, so scoring over all pairs would not be meaningful for this dataset. WDC-Four-Domains is scored in the same way on its 4,376 human-verified pairs. Because its identifier-based gold standard has no unlabeled duplicates, Appendix~\ref{app:datasets} also reports its scores over all pairs.
We report two further measures. The \emph{reach} of a set of candidate lists is the share of true pairs whose two records fall inside the same candidate list. The blocking literature calls this quantity pair completeness \citep{christen2012survey}, and it bounds the recall of the decisions made on those lists before transitive closure. Differences between scores are reported in points, one point being 0.01. The \emph{cost} of a run
is the list price of all its model calls at the prices of Section~\ref{sec:setup-models}, including, for Blueprint, the two design calls and the filter calls. The identity-rules call and its filter calls, which the two runs on a dataset share, are counted in full in each run. Every cell in the result tables reports a single run (Section~\ref{sec:discussion}).

%% file: sections/results.tex
\section{Results}
\label{sec:results}

The results follow the three questions of Section~\ref{sec:setup} and are completed by an analysis of the entity
round and an ablation.

\subsection{Accuracy and cost}
\label{sec:results-main}

Table~\ref{tab:main} reports the end-to-end $F_1$ of every method on the six datasets under both local models,
and Tables~\ref{tab:main-full} and~\ref{tab:main-full-b} in the appendix list precision, recall and cost for every
run. The rows labeled Blueprint report the method as described in Section~\ref{sec:method}, with the privacy filter applied to both design calls and without the selectivity condition (Section~\ref{sec:results-ablation}). The row labeled ``record round only'' ends after the record round, so the difference between the two rows is the contribution of the entity round.

\begin{table}[tbp]
\caption{End-to-end $F_1$ on the six datasets with each local model, one run per cell. Best value per
column in bold, second best underlined. The gain row is the difference between Blueprint and the best prior
method in that column. WDC and WDC-Four-Domains are scored on their labeled test pairs, the other four over
all gold pairs. ``Record round only'' is Blueprint stopped after its record round. Precision, recall and cost for every run are reported in Tables~\ref{tab:main-full} and~\ref{tab:main-full-b} in the appendix. WDC-4D denotes WDC-Four-Domains.}
\label{tab:main}
\small
\centering
\setlength{\tabcolsep}{4pt}
\begin{tabular}{@{}>{\raggedright\arraybackslash}p{4.1cm}*{6}{>{\raggedleft\arraybackslash}p{1.35cm}}@{}}
\toprule
Method & WDC & WDC-4D & WDC-Multi & Citations & Songs & Patients \\
\midrule
\multicolumn{7}{@{}l}{\emph{Open-weight local model (gpt-oss-120b)}} \\
LLM-CER & 0.334 & 0.344 & 0.459 & 0.784 & 0.560 & 0.438 \\
Batched pairwise prompt & 0.667 & 0.798 & 0.671 & 0.805 & 0.405 & 0.669 \\
Select prompt & \underline{0.779} & 0.853 & 0.805 & 0.881 & 0.699 & 0.747 \\
Blueprint, record round only & 0.769 & \underline{0.877} & \underline{0.828} & \underline{0.966} & \textbf{0.979} & \underline{0.805} \\
\rowcolor{black!8} Blueprint & \textbf{0.800} & \textbf{0.901} & \textbf{0.849} & \textbf{0.969} & \underline{0.975} & \textbf{0.810} \\
Gain over the best prior method & $+0.021$ & $+0.048$ & $+0.044$ & $+0.088$ & $+0.276$ & $+0.063$ \\
\midrule
\multicolumn{7}{@{}l}{\emph{Closed local model (GPT-5-nano, hosted)}} \\
LLM-CER & 0.327 & 0.299 & 0.448 & 0.771 & 0.531 & 0.255 \\
Batched pairwise prompt & 0.682 & 0.775 & 0.665 & 0.715 & 0.218 & 0.668 \\
Select prompt & \underline{0.710} & 0.820 & 0.769 & 0.861 & 0.513 & 0.737 \\
Blueprint, record round only & 0.675 & \underline{0.852} & \underline{0.817} & \underline{0.928} & \underline{0.887} & \underline{0.746} \\
\rowcolor{black!8} Blueprint & \textbf{0.796} & \textbf{0.875} & \textbf{0.839} & \textbf{0.943} & \textbf{0.935} & \textbf{0.779} \\
Gain over the best prior method & $+0.086$ & $+0.055$ & $+0.070$ & $+0.082$ & $+0.404$ & $+0.042$ \\
\bottomrule
\end{tabular}
\end{table}

Blueprint is the most accurate method on all twelve combinations of dataset and local model. On WDC-Four-Domains scored over all pairs (Table~\ref{tab:fourdomains-all}), however, it ties the select prompt with the open-weight model and falls below its own record round with both models. Its margin over the best prior method is 2 to 28 $F_1$ points with the open-weight model and 4 to 40 with the closed one. The best prior method is the select prompt in eleven of the twelve cases. Three observations qualify these margins. First, the gain is largest where the prior methods lose recall. On
Songs they recover between 13\% and 55\% of the true pairs, whereas the recall
of Blueprint is $0.993$ with the open-weight model and $0.942$ with the closed one. Second, the record round alone already exceeds every prior method in ten of the twelve cases. The exceptions are the two WDC cases: with the open-weight model, the record round is 1 point below the select prompt, and with the closed model it is 3.5 points below the select prompt and 0.7 below the batched prompt. Because the card raises recall at the level of the individual decision on WDC (Section~\ref{sec:results-card}), the present experiments do not explain this shortfall. Third, the entity round contributes more with the closed model. With that model, the entity round adds 12 points on WDC, 5 on Songs and 1.5 to 3.3 on the other four datasets. On WDC, it is the entity round that places Blueprint above the select prompt. In one case the entity round lowers $F_1$: on Songs with the open-weight model, the record round alone scores $0.979$ and the full method $0.975$, because recall was already $0.989$ and the entity round lowered precision from $0.968$ to $0.958$. For reference, the published supervised SC-Block$+$Ditto pipeline, trained on labeled pairs, reaches an $F_1$ of $0.768$ on the same WDC test pairs \citep{brinkmann2024scblock}.

Blueprint costs more than the prompt baselines. On the three product datasets its cost is 1.9 to 2.8 times that of the select prompt (\$6 to \$9, against \$2 to \$4, for 10,000 records), and on the three larger datasets it is 3.3 to 5.2 times as high (\$25 to \$49, against \$7 to \$9, for about 50,000 records). Most of the difference has two sources: Blueprint makes
up to two calls to the local model per record where the select prompt makes one, and its calls are longer, since a list may
hold up to 59 candidates where the select prompt shows the $k$ nearest neighbors. The design calls and the filter calls add the remaining \$0.7 to \$2.5 per run. The costs reported for Blueprint are upper bounds: they are those of candidate lists without the selectivity
condition, which removes a quarter to three quarters of the candidates (Section~\ref{sec:results-ablation}). LLM-CER is the cheapest method by a wide margin, because its own blocker presents far fewer records to the model. Its $F_1$ on the three product datasets, however, is 0.30 to 0.46, against 0.67 to 0.80 for the batched prompt.

The open-weight model is the more accurate local model of the two, although the entity round narrows the gap on five of the six
datasets. Given the same blocks without a card, the open-weight model selects about half of the true pairs on both WDC and Songs (Table~\ref{tab:probe}, first row), whereas the closed model selects 36\% on WDC and 22\% on Songs. After the record round the closed model scores 2 to 9 points below the open-weight
one on five datasets and 1 point below on WDC-Multi.
After the entity round the gap is 0.4 to 4 points, and on WDC the closed model's $0.796$ is within half a point of
the open-weight model's. The closed model costs up to a third less per run than the open-weight one, and about the same on Songs, although its list prices are a third as high for input and two thirds as high for output. Most of the tokens it generates are reasoning tokens, which are billed as output.

\subsection{Evidence required by the identity rules}
\label{sec:results-card}

The card is the part of the identity rules that the local model reads, so this experiment varies the card.
Table~\ref{tab:probe} isolates its effect on the matching decision itself, before transitive closure and before the
entity round, for four ways of generating it. We repeat the anchored decision under each card on a fixed sample of record-round blocks in two groups. The first group contains the blocks in which the target and a candidate form a labeled true pair: 828 blocks on WDC, covering 415 of the 500 labeled positive pairs, and 700 blocks on Songs, covering 1,213 gold pairs. The second group comprises 300 blocks that hold only labeled non-matches.

\begin{table}[tbp]
\caption{Recall and precision of the anchored decision under four cards, gpt-oss-120b at low reasoning. Recall and precision are measured on the
record-round blocks that contain a labeled pair, before closure and before the entity round: recall is
the share of true pairs the model selects in a block that shows both, precision the share of its selections
that are true. The last two rows are cards that the hosted model generated without access to any real record. The last row is the card that Blueprint uses.}
\label{tab:probe}
\small
\centering
\newcolumntype{Y}{>{\centering\arraybackslash}p{1.9cm}}
\begin{tabular}{@{}l@{\hspace{8pt}}@{}Y@{}Y@{}p{12pt}@{}Y@{}Y@{}}
\toprule
 & \multicolumn{2}{c}{WDC (415 pos., 727 neg.)} & & \multicolumn{2}{c}{Songs (1,213 pos., 965 neg.)} \\
\cmidrule(lr){2-3}\cmidrule(lr){5-6}
Card in the prompt & Recall & Precision & & Recall & Precision \\
\midrule
none (generic rules only) & 0.518 & 0.915 & & 0.466 & 1.000 \\
400 real records & 0.684 & 0.922 & & 0.478 & 1.000 \\
400 rewritten records & 0.655 & 0.913 & & 0.383 & 1.000 \\
400 rewritten records $+$ 100 rewritten pairs & 0.672 & 0.909 & & \textbf{0.946} & 0.999 \\
\bottomrule
\end{tabular}
\end{table}

The evidence that the identity rules require depends on where the knowledge of identity resides. On WDC, it is general knowledge about which identifier determines the identity of each product type, so a card generated from individual records suffices: it raises recall by 17 points at unchanged precision. On Songs, the decisive fact is a convention of the dataset: duration and release vary within one song. Individual records do not reveal this convention: a card generated from real records leaves recall almost unchanged, and one generated from rewritten records lowers it. The 100 unlabeled near-duplicate pairs supply it. With them, recall on Songs rises from $0.383$ to $0.946$, with one false selection among 965 hard negatives. The card now states that duration and release vary within a song, and the local model no longer
rejects exact matches on artist and title. This result is consistent with the premise that the variation within an entity is observable only in pairs.
The same effect appears with the closed model: with the card generated from pairs, its record-round $F_1$ on Songs is
$0.887$, against $0.726$ with the card generated from real records and $0.565$ with no card.

\subsection{Cost and disclosure of the privacy filter}
\label{sec:results-privacy}

The third question has two parts. The first is the cost in accuracy of generating the card from rewritten rather than real data, which the last three rows of Table~\ref{tab:probe} measure. When the card is generated from records alone,
rewriting them costs three points of recall on WDC and about ten on Songs. The Songs card generated from rewritten records lists a materially different duration as a variant, which the card from real records does not. Part of that gap may also reflect variation between design calls, which was not measured. With the rewritten pairs added, the card is within about a point of
the card from real records on WDC and far above it on Songs. The comparison is incomplete in one respect: a card generated from real pairs was not evaluated, so the cost of rewriting the pairs themselves remains unmeasured.

The second part is what the hosted model received (Table~\ref{tab:runs}, last three columns, and Table~\ref{tab:exposure-full} in the appendix, which lists every design call). In each run, the hosted model received 600 rewritten records and between 209 and 1,201 rewritten pairs across its two calls. Counting both records of every pair, these are rewritten versions of at most 2\% to 11\% of a dataset's records, depending on the dataset. None contained an identifying value of the record it rewrote (as defined in Section~\ref{sec:method-filter}): the validator replaced between 6 and 129 values that the filter model had left in place, and withheld at most 2 pairs or records per run. The identity-rules call cost between \$0.17 and \$0.29 per dataset (Appendix~\ref{app:detail} lists what each design call returned).

Because Eq.~\eqref{eq:valid} checks each rewrite only against its own record, we also compared every rewritten record with all records of its dataset. Fragments of other records were common (75\% to 96\% of rewritten records), since synthetic numbers and names are drawn from the same space as real ones. No rewritten record shared three or more identifying tokens with any single record on Patients, Songs or Citations; on each product dataset, 5 to 30 did, mostly realistic product specifications written by the filter model.

\begin{table}[tbp]
\caption{The twelve recorded runs, with candidate lists recorded before the selectivity condition was applied. Calls are execution calls in the record round and in the entity round, and calls per record counts both. $F_1$ is given after the record round and at the end. ``Sent'' is the number of rewritten
records and rewritten pairs the hosted model received over the run; ``replaced'' is the number of values the validator replaced; ``withheld'' the number of pairs or records withheld. Table~\ref{tab:exposure-full} in the appendix lists every design call.}
\label{tab:runs}
\footnotesize
\centering
\setlength{\tabcolsep}{2.5pt}
\resizebox{\textwidth}{!}{%
\begin{tabular}{@{}llrrrcrrrr@{}}
\toprule
Dataset & Model & Calls (record) & Calls (entity) & Calls / rec. & $F_1$, record $\rightarrow$ final & Largest cluster & Sent (rec. / pairs) & Replaced & Withheld \\
\midrule
WDC & open & 9,890 & 2,011 & 1.19 & $0.769 \rightarrow 0.800$ & 69 & 600 / 209 & 51 & 0 \\
WDC & closed & 9,890 & 2,682 & 1.26 & $0.675 \rightarrow 0.796$ & 82 & 600 / 222 & 39 & 1 \\
WDC-4D & open & 9,938 & 3,070 & 1.30 & $0.877 \rightarrow 0.901$ & 50 & 600 / 213 & 129 & 1 \\
WDC-4D & closed & 9,938 & 3,003 & 1.29 & $0.852 \rightarrow 0.875$ & 72 & 600 / 215 & 112 & 1 \\
WDC-Multi & open & 9,957 & 4,189 & 1.41 & $0.828 \rightarrow 0.849$ & 31 & 600 / 230 & 86 & 0 \\
WDC-Multi & closed & 9,957 & 4,174 & 1.41 & $0.817 \rightarrow 0.839$ & 37 & 600 / 227 & 96 & 2 \\
Citations & open & 49,449 & 44,856 & 1.84 & $0.966 \rightarrow 0.969$ & 12 & 600 / 259 & 26 & 1 \\
Citations & closed & 49,449 & 45,057 & 1.84 & $0.928 \rightarrow 0.943$ & 12 & 600 / 259 & 24 & 1 \\
Songs & open & 49,093 & 42,534 & 1.83 & $0.979 \rightarrow 0.975$ & 32 & 600 / 251 & 8 & 1 \\
Songs & closed & 49,093 & 45,705 & 1.90 & $0.887 \rightarrow 0.935$ & 31 & 600 / 252 & 6 & 1 \\
Patients & open & 49,790 & 45,225 & 1.90 & $0.805 \rightarrow 0.810$ & 4 & 600 / 1,201 & 121 & 1 \\
Patients & closed & 49,790 & 46,119 & 1.92 & $0.746 \rightarrow 0.779$ & 4 & 600 / 1,111 & 88 & 0 \\
\bottomrule
\end{tabular}}
\end{table}

\subsection{Contribution of the entity round}
\label{sec:results-rounds}

Table~\ref{tab:runs} reports the execution calls of each round, the $F_1$ after each round and the largest cluster of every run (at most 82 records), Table~\ref{tab:rounds} in the appendix adds precision and recall after each round, and Table~\ref{tab:reach} reports the reach of the candidate sets.

\begin{table}[tbp]
\caption{Reach of the candidate sets: the share of all gold pairs of a dataset, after transitive closure, that fall inside the same candidate list. For WDC and WDC-Four-Domains this denominator is the full identifier-based gold
standard, not the labeled test pairs on which they are scored. The first row counts a pair when one record is
the target of a list and the other one of its candidates, and the second row counts it when both records appear anywhere in one list. The nearest-neighbor pairs are those that the select and batched prompts decide. The entity-round lists are those
of the runs with the open-weight model, and a pair merged in the record round counts as reached. The reach of the closed model's lists differs by at most 0.003.}
\label{tab:reach}
\small
\centering
\setlength{\tabcolsep}{4pt}
\begin{tabular}{@{}>{\raggedright\arraybackslash}p{5.2cm}*{6}{>{\raggedleft\arraybackslash}p{1.5cm}}@{}}
\toprule
Candidate set & WDC & WDC-4D & WDC-Multi & Citations & Songs & Patients \\
\midrule
Record-round lists, target against candidate & 0.762 & 0.785 & 0.906 & 1.000 & 0.968 & 0.948 \\
Record-round lists, both records in one list & 0.991 & 0.921 & 0.949 & 1.000 & 0.999 & 0.954 \\
Nearest-neighbor pairs (select and batched prompts) & 0.762 & 0.724 & 0.887 & 1.000 & 0.968 & 0.948 \\
Entity-round lists, both units in one list & 0.998 & 0.991 & 0.981 & 1.000 & 1.000 & 0.999 \\
\bottomrule
\end{tabular}
\end{table}

The entity round adds between $0.3$ and $12.1$ points of $F_1$ in eleven of the twelve runs and lowers it by $0.4$ in one.
Its gain is largest on WDC, at 3 and 12 points, where the pairs decided in the record round cover 76\% of the gold
pairs, and smallest on Citations, at 0.3 and 1.5, where they cover every pair. 

On WDC, the contribution of the entity round comes from the representative rather than from the candidate set. Two experiments with the open-weight model separate these two sources. In the first, we repeat the anchored decision over individual records with the designed keys as the only change. The lists then cover 99\% of the gold pairs, yet the run ends at an $F_1$ of $0.763$, below the record round's $0.769$: given nearly every true pair, the record-level decision rejects the same pairs again, and 90 of its 111 missed labeled pairs were in its lists. The second is the same decision over the representatives, which is the entity round of Table~\ref{tab:main} and reaches $0.800$. On this dataset, the designed keys are therefore at least as good a candidate generator as the conventional blocker. The gain comes instead from the merged record, which combines a brand from one offer with a model code from another and can make a previously rejected pair decidable.

\subsection{Ablation: partitioning key blocks}
\label{sec:results-ablation}

Section~\ref{sec:method-entity} argued against an alternative design, in which the key functions group the representatives into key blocks of up to 60 units and the local model partitions each block in one call.
Table~\ref{tab:ablation} compares the two designs on the same twelve runs, with the same record round.

\begin{table}[tbp]
\caption{The entity round against the alternative design that partitions key blocks: $F_1$ at the end of each run,
with the same record round in both. We ran the partition design for up to three rounds.}
\label{tab:ablation}
\small
\centering
\begin{tabular}{@{}lrrrrrr@{}}
\toprule
 & WDC & WDC-4D & WDC-Multi & Citations & Songs & Patients \\
\midrule
\multicolumn{7}{@{}l}{\emph{Open-weight local model}} \\
Record round & 0.769 & 0.877 & 0.828 & 0.966 & 0.979 & 0.805 \\
Partition of key blocks & 0.802 & 0.901 & 0.833 & 0.966 & 0.979 & 0.805 \\
Entity round & 0.800 & 0.901 & 0.849 & 0.969 & 0.975 & 0.810 \\
\midrule
\multicolumn{7}{@{}l}{\emph{Closed local model (hosted)}} \\
Record round & 0.675 & 0.852 & 0.817 & 0.928 & 0.887 & 0.746 \\
Partition of key blocks & 0.719 & 0.856 & 0.712 & 0.928 & 0.907 & 0.718 \\
Entity round & 0.796 & 0.875 & 0.839 & 0.943 & 0.935 & 0.779 \\
\bottomrule
\end{tabular}
\end{table}

The partition design raised $F_1$ on WDC and WDC-Four-Domains with both models, by 0.4 to 4.4 points,
changed it by at most 2 points on Citations and Songs, and with the closed model fell below the select prompt on WDC-Multi and Patients. The key blocks and the model's responses reveal the mechanism. Because key design targets recall, some key functions are coarse and assemble key blocks of 13 to 60 unrelated units e.g., a car lease, a golf club and two bicycles under the key
``hybrid.'' When asked to partition such a block, the closed model merged up to 43 units in a single response. Because each unit is a cluster, one such response created up to 943 false pairs. When we reject the responses that merge many units after the fact, most of the loss is recovered. The remainder consists of two-unit merges of similar entities.

The entity round removes this mechanism by construction, since there is no key block to partition and a coarse key only lengthens a list that is decided for one target at a time. It also matches the partition design to within 0.2 points where that design succeeded, in one round rather than three. Two further checks concern the entity round itself. A second round, with
keys redesigned from the first, changed $F_1$ by between $-1.0$ and $+0.7$ points in the nine runs that included it, with no consistent direction. The method therefore uses a single entity round. Applying the selectivity condition of Section~\ref{sec:method-entity}
to the recorded responses of these runs changes $F_1$ by at most 0.2 points while removing 25\% to 75\% of the
candidates, so the costs reported for Blueprint are upper bounds.

\subsection{Summary}
\label{sec:results-summary}

On the first empirical research question, Blueprint exceeds the strongest prior method on every dataset under both local models, by
2 to 28 $F_1$ points with the open-weight model and 4 to 40 with the closed one, at 1.9 to 5.2 times the cost of
the select prompt. On the second question, the identity rules required near-duplicate pairs where identity is a convention of the dataset, whereas individual records sufficed where it is general knowledge. Rewritten pairs conveyed the convention.
On the third question, rewriting the design inputs costs three to ten points of recall in the matching decision when the card is generated from records alone. With the rewritten pairs included, the card is within about a point of the card from
real records on WDC and far above it on Songs. The hosted model received about 800 to 1,800 rewritten records and pairs per run, itemized in Table~\ref{tab:exposure-full}, and no identifying value of the records they rewrote. The
open-weight model is the more accurate local model of the two, and the margin over the prior methods holds with both.

%% file: sections/discussion.tex
\section{Discussion}
\label{sec:discussion}

The paper started from a constraint: the knowledge and reasoning of a hosted model must be used without sending it a real record.
The results indicate that this is possible and, for the identity rules, support the first principle of the method: the rules depend on the form of the data rather than on its values. The blocking keys were generated only from rewritten evidence and were not compared with keys generated from real records. The hosted model contributes a statement of the criterion by which two records denote the same entity, and a set of blocking keys. Both are statements
about attributes, formats and conventions, and neither refers to a particular value. Records rewritten with synthetic values of the same form can therefore carry the information that the hosted model requires. The
measured cost of rewriting was three to ten points of recall in the matching decision when the identity rules were generated from records alone, and about one
point on WDC once pairs were included. What must be disclosed to use a hosted model for design is thus
the form of the data and the differences within a pair, not the values.

The second principle was that the matching criterion can be stated once per dataset. Under a generic instruction,
the open-weight model selected about half of the true pairs that were shown to it in the same block, at a precision
above $0.9$. Its errors were rejections of true matches, which a card stating the criterion for the entity type reduced on both datasets examined, and on Songs, also for the closed model. On these datasets, the criterion given to a local model was therefore a major limit on its recall. What the criterion must be generated from depends on where the knowledge of identity resides. In these experiments, individual records sufficed where identity follows from general knowledge, as for product identifiers. Pairs were needed where identity is a convention of the dataset, plausibly because a convention such as the variation of durations within one song is a relation between two records. These results agree with \citet{peeters2025entity},
who found that matching rules improved weaker open models but not GPT-4. They extend that finding: the rules need not be written by hand or derived from labeled pairs, and the model that generates them need not access the data. They also
qualify the observation that the pairwise decision is near a ceiling \citep{smith2026opensanctions}: for the two
local models studied in this paper, the decision under a generic instruction was far from such a ceiling.

The third principle was that resolution should continue from records to entities, with candidates designed from
the decisions already made. On WDC, the designed keys reached 99\% of the gold pairs, as many as the lists of the conventional blocker. However, repeating the decision over individual records under those keys did not improve on the record round, because the local model rejected the same pairs again. The gain came from the representative. A merged record combines
attributes that no single record holds, such as a brand from one offer and a model code from another, and can make a previously rejected pair decidable. This is the argument of merge-based resolution \citep{benjelloun2009swoosh}, which these results suggest carries over to LLM matching. How the decision is posed also matters: comparing one target with its candidates limits the effect of a coarse key to a longer list, whereas partitioning a key block allowed a single response to merge up to 43 unrelated entities.

Blueprint is intended for an organization that holds data it may not share, such as patient records or customer
files, and that can run an open-weight model locally. The method presupposes that model for all matching and rewriting, two design calls to the hosted model per dataset, and a conventional blocker for the record round. Its output
is a partition with one representative per entity and a log of every item that was sent, so that the
disclosure can be audited afterward. Blueprint cost 1.9 to 5.2 times as much as the select prompt, or \$0.5 to \$1.0 per thousand records at list prices. No component was designed for a particular domain: the entity types, the cards and the keys were generated per dataset by the hosted model, while the generic rules and the privacy filter were the same for products, citations, songs and patient records.

We note some limitations that apply to Blueprint. The first limitation is the scope of the privacy guarantee. The guarantee is syntactic: the validator ensures that neither an identifying token of a rewritten record nor a non-empty value of it in unchanged form is sent to the hosted model. It
does not bound what the form of the values and the ordinary words left in place reveal to an adversary with
auxiliary knowledge of the dataset. Moreover, because the validator compares whole tokens, a synthetic value that closely resembles the one it replaces passes the check. Nor does the validator compare a rewrite with the rest of the dataset. Fragments of other records were common, although no rewritten patient record shared three or more identifying tokens with any single patient (Section~\ref{sec:results-privacy}). Whether the filter can be given a formal guarantee, such as differential
privacy, remains open and is left for future research. Blueprint's guarantee also covers only the design calls. With the open-weight local model, all matching and rewriting can run within the organization, although in these experiments that
model was accessed through a hosted deployment standing in for a local one. With the closed local model, which is itself a hosted service, only the design calls are kept free of real records.

Two further limitations concern the method. First, merges are never undone, and no merge of the entity round is verified before it is applied. The entity round lost between 1 and 10 points of precision for the recall it gained, mostly by merging two similar but distinct entities, such as the youth and adult versions of a glove or two patients with the same name. On WDC-Four-Domains, the score over all pairs fell while the score over the verified pairs rose (Appendix~\ref{app:datasets}). Second, the identity rules and the keys are generated once, from one sample, and are not revised. The record round also used a single conventional blocker.

The remaining limitations concern the evaluation itself. Every result is a single run of a stochastic procedure, so its variance is unknown; in particular, that of the design calls. Although the number of calls grows linearly with the number of records, datasets larger than about 50,000 records were not measured. The gold standards have limits of their own. The identifier-based labels of WDC are noisy in both directions, separating offers with identical titles and
merging a replica with the genuine watch or two pack sizes of one product. The within-source pairs of Citations are inferred by transitive closure. The three new datasets are synthetic or
constructed, and the patient benchmark is only as realistic as the measurements to which it is calibrated. Five of the six datasets are drawn from public sources and may appear in the training data of the models, whereas the patient benchmark, generated for this study, cannot. Finally, we did not evaluate a card generated from real pairs. Such a card would isolate the cost of rewriting the pairs.

%% file: sections/conclusion.tex
\section{Conclusion}
\label{sec:conclusion}

This paper addressed entity resolution on data that may not leave the organization that holds it. In this setting, the largest language models are available only as hosted services and cannot be given the records. Blueprint
separates the design of a resolution from its execution. A hosted model generates the identity rules and the blocking keys from records and pairs that a privacy filter has rewritten. A local model performs all matching, first
over the records and then over the representatives of the entities it has formed. On six datasets, including a new
benchmark of patient registrations, Blueprint exceeded the strongest of three prior LLM-based methods run on the same local models. Its margin was 2 to 28 $F_1$ points with an open-weight model and 4 to 40 with a closed one, at 1.9 to 5.2 times the cost of the select prompt. By the definition of Section~\ref{sec:method-filter}, no item sent to the hosted model contained an identifying value of the record it rewrote.

Two findings may hold beyond Blueprint. First, on the datasets examined, the matching criterion given to a local model was a major limit on its recall. A hosted model could generate that criterion without access to the data: individual records sufficed where identity follows from general knowledge, and unlabeled near-duplicate pairs were needed where it is a convention of the dataset. Second, on WDC, where the two effects were separated, the gain of resolving at the level of entities came from comparing merged records rather than from retrieving better candidates. The privacy guarantee is syntactic
and does not bound what the form of the rewritten data reveals. Directions for future work are a formal guarantee for the filter, verification of merges before they are applied,
repeated runs and larger datasets.

%% file: sections/appendix.tex
\section{Prompts}
\label{app:prompts}

The prompts below are reproduced verbatim, with placeholders in angle brackets where attribute names, records or
cards are inserted. The prompts also use other names for some objects of the method: the identity rules, and each card, are an \emph{identity theory}, an entity type is usually a \emph{kind}, the dataset is sometimes a \emph{collection} and the form of a value is its \emph{shape}. Every call also carries a schema for its response, which is not reproduced. Records are serialized as \texttt{attribute=value} pairs separated by vertical bars,
with empty attributes left out.

\subsection{Identity rules (hosted model, once per dataset)}
\label{app:prompt-rules}
System message:
\begin{quote}\small\ttfamily\raggedright
\noindent You are a domain expert designing an IDENTITY THEORY for entity resolution over one dataset.\par
\noindent Records have the fields: \textless{}attribute names\textgreater{}. Two records are the SAME entity when they denote the same real-world thing at the level this dataset uses.\par
\medskip
\noindent You may also be shown the collection's MOST SIMILAR RECORD PAIRS: unlabelled, but most are two descriptions of the same thing. Use them to learn which fields actually vary between probable duplicates in THIS data (those differences are HARMLESS) and which differences separate distinct things; do not assume from general knowledge that a field must agree if the pairs show it varying.\par
\medskip
\noindent Do three things, all specific to THIS data (not generic advice):\par
\noindent 1. TAXONOMY: list the KINDS of things in the dataset (short names). Use a single kind if the data is homogeneous; otherwise the kinds that matter because they are identified differently. Add 'other' for the rest.\par
\noindent 2. CLASSIFIER: write a fast, deterministic python function type\_of(r: dict) -\textgreater{} str using keywords/regexes over the fields, returning one of the kinds or 'other'. Standard library only.\par
\noindent 3. CARDS: for every kind (including 'other'), write an identity card in plain text, at most 120 words, with four labelled parts:\par
\noindent    (a) IDENTIFIES: what identifies an entity of this kind (fields, codes, patterns; which are decisive alone, which need corroboration);\par
\noindent    (b) HARMLESS: differences between sources that do NOT change identity (language, word order, retailer wording, missing values, price, formatting...);\par
\noindent    (c) VARIANT: attributes whose difference makes a DIFFERENT entity (size, capacity, colour, pack count, edition, generation, model suffix, release, version...);\par
\noindent    (d) SAME MEANS: one sentence stating what 'same' means for this kind here.\par
\medskip
\noindent Return ONE \textasciigrave{}\textasciigrave{}\textasciigrave{}python code block defining: TYPES (list of str), type\_of(r), CARDS (dict: every type and 'other' -\textgreater{} card text). No other code.\par
\end{quote}

User message: one line naming the dataset, what a record is and the total number of records; the $n_s$
rewritten records, one per line; then, under the heading \textasciigrave{}\textasciigrave{}MOST SIMILAR RECORD PAIRS (unlabelled; most are
duplicates; note what differs within a pair),'' the $n_p$ rewritten pairs, two lines each separated by a
marker line.

\subsection{Anchored decision (local model, record round and entity round)}
\label{app:prompt-anchor}
System message, followed by the card of the target's type:
\begin{quote}\small\ttfamily\raggedright
\noindent You are an entity resolution expert.\par
\medskip
\noindent You are given one TARGET item and a numbered list of CANDIDATE items from its candidate block. Select every candidate that denotes the SAME real-world entity as the target.\par
\medskip
\noindent Rules: for a candidate to be selected, its identity-bearing attributes must refer to the same thing as the target's; surface variance in form is fine (spelling, accents, abbreviation, word order, punctuation, truncation, formatting, translation of generic words, missing values). Do NOT select a candidate when a qualifier, edition, part, model, size, quantity, version or sub-type appears on one side only or differs. Agreement on a common value is weak evidence; agreement on a rare value is strong. Weigh numeric attributes (price, size, duration, count) asymmetrically: close agreement supports a match, a large gap raises the bar and needs additional agreeing evidence. If one item states a model, part or product code that the other lacks or contradicts, do not select unless the rest of the record makes the identity certain. A wrong match cannot be undone later; a missed match can be repaired in a later round. When genuinely unsure, do not select.\par
\medskip
\noindent If you select at least one candidate, also write one canonical representative record consolidating the target and the selected candidates: the fullest correct value of every attribute, in standardized form (normalize casing, punctuation and spacing; drop obvious junk). If you select none, copy the target's values into the representative.\par
\medskip
\noindent Return ONLY JSON of the form \{\textquotedbl{}matches\textquotedbl{}:[\textless{}candidate numbers\textgreater{}],\textquotedbl{}rep\textquotedbl{}:\{\textquotedbl{}\textless{}attribute\textgreater{}\textquotedbl{}:\textquotedbl{}...\textquotedbl{}, ...\}\}. Use each candidate number at most once; an empty list means no candidate matches.\par
\end{quote}
\begin{quote}\small\ttfamily\raggedright
\noindent The target is of kind: \textless{}kind\textgreater{}. Identity theory for this kind (apply it; where it conflicts with the generic rules above, it takes precedence):\par
\noindent \textless{}card of the kind\textgreater{}\par
\end{quote}

User message, for a target with two candidates (illustrative values):
\begin{quote}\small\ttfamily\raggedright
\noindent Target: title=Example Watch Ref. 1234-5 | brand=Maker | price=199.00 | description=stainless, 40 mm\par
\medskip
\noindent Candidates:\par
\noindent [1] title=Maker Example Watch 1234-5 steel | price=189.99\par
\noindent [2] title=Example Watch Ref. 1234-7 | brand=Maker | price=205.00 | description=rose gold, 40 mm\par
\end{quote}

\subsection{Partition of key blocks (local model, the alternative design of Section~\ref{sec:results-ablation})}
\label{app:prompt-resolve}
System message, followed by the cards of the two most frequent types in the key block:
\begin{quote}\small\ttfamily\raggedright
\noindent You are an entity resolution expert.\par
\medskip
\noindent You are given ALL items of one candidate block. Group the items that denote the SAME real-world entity.\par
\medskip
\noindent Rules: for items to be grouped, their identity-bearing attributes must refer to the same thing; surface variance in form is fine (spelling, accents, abbreviation, word order, punctuation, truncation, formatting, translation of generic words, missing values). Do NOT group items when a qualifier, edition, part, model, size, quantity, version or sub-type appears on one side only or differs. Agreement on a common value is weak evidence; agreement on a rare value is strong. Weigh numeric attributes (price, size, duration, count) asymmetrically: close agreement supports a merge, a large gap raises the bar and needs additional agreeing evidence. If one item states a model, part or product code that the other lacks or contradicts, keep them apart unless the rest of the record makes the identity certain. A wrong merge cannot be undone later; a missed merge can be repaired in a later round. When genuinely unsure, keep items apart.\par
\medskip
\noindent For EACH group of two or more items, also write one canonical representative record consolidating its members: the fullest correct value of every attribute, in standardized form (normalize casing, punctuation and spacing; drop obvious junk).\par
\medskip
\noindent Return ONLY JSON of the form \{\textquotedbl{}clusters\textquotedbl{}:[\{\textquotedbl{}members\textquotedbl{}:[\textless{}item ids\textgreater{}],\textquotedbl{}rep\textquotedbl{}:\{\textquotedbl{}\textless{}attribute\textgreater{}\textquotedbl{}:\textquotedbl{}...\textquotedbl{}, ...\}\}]\}.\par
\noindent List ONLY groups with two or more members; every item id you do not list is a singleton. Use each item id at most once.\par
\end{quote}
\begin{quote}\small\ttfamily\raggedright
\noindent The items are mostly of kind: \textless{}kind 1\textgreater{}, \textless{}kind 2\textgreater{}. Identity theory per kind (apply it; where it conflicts with the generic rules above, it takes precedence):\par
\noindent [\textless{}kind 1\textgreater{}] \textless{}card\textgreater{}\par
\noindent [\textless{}kind 2\textgreater{}] \textless{}card\textgreater{}\par
\end{quote}

The user message lists the units of the key block, each as its representative followed by up to three of its member records.

\subsection{Key design (hosted model, once per run)}
\label{app:prompt-keys}
System message:
\begin{quote}\small\ttfamily\raggedright
\noindent You are an expert in entity resolution designing BLOCKING KEY functions for a dataset of records with the attributes [\textquotedbl{}\textless{}attribute 1\textgreater{}\textquotedbl{}, \textquotedbl{}\textless{}attribute 2\textgreater{}\textquotedbl{}, \textquotedbl{}...\textquotedbl{}].\par
\medskip
\noindent A blocking key function maps one record to a LIST of short key strings. Two records are compared later if they share at least one key.\par
\medskip
\noindent THE ONLY OBJECTIVE IS RECALL: every pair of records that denotes the same real-world entity should share at least one key. A separate matching step later examines every co-blocked pair and rejects non-duplicates -- so you must NEVER try to keep similar-but-distinct records apart, and never add attributes to a key in order to separate records. The only constraint besides recall is block size: keep the largest block under \textasciitilde{}500 records and total candidate pairs within a few hundred thousand.\par
\medskip
\noindent Derive the surface variance your keys must tolerate from the evidence below (do not assume a domain). Rules for the keys:\par
\noindent - Keys must be GENERAL RULES (normalization, tokenization, character/phonetic signatures, splitting compound values, alias handling). Do NOT hard-code any literal value taken from the examples.\par
\noindent - Provide 3 to 4 schemes that use DIFFERENT signals (e.g. exact normalized attribute combinations; token/anchor based; character-level fuzzy signature; tolerant handling of missing or compound attributes), simplest first. A pair only needs to be caught by ONE scheme.\par
\medskip
\noindent Return ONLY one fenced python code block defining:\par
\medskip
\noindent SCHEMES = \{\textquotedbl{}scheme\_name\textquotedbl{}: function, ...\}\par
\medskip
\noindent Each function takes a dict r with string attributes [\textquotedbl{}\textless{}attribute 1\textgreater{}\textquotedbl{}, \textquotedbl{}\textless{}attribute 2\textgreater{}\textquotedbl{}, \textquotedbl{}...\textquotedbl{}] (use r.get(name, \textquotedbl{}\textquotedbl{})) and returns a list of key strings (usually 1-3). Deterministic, fast, standard library only (re, unicodedata, hashlib allowed). Each scheme self-contained; one comment line per scheme. No code outside the single code block except comments.\par
\end{quote}

The user message contains the rewritten evidence of the record round: the most divergent pair of each sampled merged
cluster, labeled by the attributes that differ; the rewritten kept-apart pairs; and the $n_r$ rewritten random
records.

\subsection{Privacy filter (filter model)}
\label{app:prompt-filter}
System message for records:
\begin{quote}\small\ttfamily\raggedright
\noindent You are a privacy filter running on a private server. You will be given data records. Rewrite each record with MADE-UP values so that nothing specific survives, while keeping everything that describes the SHAPE of the data.\par
\medskip
\noindent Change: every name of a person, organisation, place, product, brand, title or work; every code, identifier, serial, part number, model number, email, phone, URL; every number, amount, date and year; every address.\par
\noindent Keep: the same fields; the same format and length pattern of every value (letters stay letters, digits stay digits, same punctuation, separators, capitalisation style and spacing; a code like WH-1000XM3B becomes a different code of the same shape); the same kind of thing (a watch listing stays a watch listing, a journal article stays a journal article, a song stays a song); ordinary descriptive words (colours, materials, units, generic nouns and adjectives, version words such as Live or Remix); empty values stay empty.\par
\noindent Never copy a specific value from the input into the output; every non-empty field must come back changed, and every number must change. Do not explain.\par
\medskip
\noindent Return ONLY JSON of the form \{\textquotedbl{}records\textquotedbl{}:[\{...\}, ...]\}: exactly one rewritten record per input record, in the same order, with the same field names.\par
\end{quote}

System message for pairs:
\begin{quote}\small\ttfamily\raggedright
\noindent You are a privacy filter running on a private server. You will be given PAIRS of data records; each pair is two descriptions of the same real-world thing, or two things that were judged different, and what matters is HOW the two records differ. Rewrite each pair with MADE-UP values so that nothing specific survives, while preserving exactly the relationship between the two records of a pair.\par
\medskip
\noindent Change: every name of a person, organisation, place, product, brand, title or work; every code, identifier, serial, part number, model number, email, phone, URL; every number, amount, date and year; every address.\par
\noindent Keep: the same fields; the same format and length pattern of every value (letters stay letters, digits stay digits, same punctuation, separators, capitalisation style and spacing); the same kind of thing; ordinary descriptive words (colours, materials, units, generic nouns, version words such as Live or Remix); empty values stay empty.\par
\noindent Consistency within a pair: the same real value must become the same made-up value in both records; a value that was spelled differently in the two records (word order, abbreviation, punctuation, an added suffix, a missing part, a different number) must be made up so that the two made-up values differ in exactly that way.\par
\noindent Never copy a specific value from the input into the output; every non-empty field must come back changed, and every number must change. Do not explain.\par
\medskip
\noindent Return ONLY JSON of the form \{\textquotedbl{}pairs\textquotedbl{}:[\{\textquotedbl{}a\textquotedbl{}:\{...\},\textquotedbl{}b\textquotedbl{}:\{...\}\}, ...]\}: exactly one rewritten pair per input pair, in the same order, with the same field names.\par
\end{quote}

The user message lists the records, or the pairs, as JSON. Each item is followed by the line \textasciigrave{}\textasciigrave{}must change:'' and the tokens that the validator requires to change. A retry repeats the item with the line
\textasciigrave{}\textasciigrave{}still present:'' and the values that remained.

\subsection{Two identity cards as generated}
\label{app:cards}
Two cards that the hosted model generated from rewritten records and pairs are reproduced in full below: one for an entity type of WDC (printer supply) and one for Songs. The sentence about duration in the song card is the one that the near-duplicate pairs contribute: the card generated from individual records did not state which numbers vary within one entity
(Section~\ref{sec:results-card}).

\begin{quote}\small
\textbf{[printer supply]} \textsc{Identifies:} Exact cartridge/ribbon/ink code is decisive even if printer
compatibility is worded differently. Otherwise require maker/family, colour, supply type, yield tier and
compatible printer series. \textsc{Harmless:} ``Genuine/original'' placement, translated colour names,
compatibility-list order, approximate yield, missing brand, packaging prose and price. \textsc{Variant:}
Cartridge code, ink versus toner versus ribbon, colour, standard/high/extra-high yield, volume, page/print yield
tier, compatible series and multipack contents. \textsc{Same means:} The same consumable SKU, colour, yield and
package quantity.

\textbf{[song]} \textsc{Identifies:} No field is decisive alone. The strongest identity is normalized
artist\_name plus the full title, including meaningful mix/performance qualifiers. Minor artist-credit
differences need corroboration from title and, when reliable, similar duration. \textsc{Harmless:} Different
release, compilation, release year, missing or implausible year, capitalization, punctuation, accents,
apostrophes, spacing, and remaster/album/LP retailer wording. Duration may differ slightly or even substantially
in this data, so it cannot reject an otherwise exact artist-title match. \textsc{Variant:} Different song title,
performer, featured artist affecting the credited performance, remix, live take, demo, instrumental,
radio/edit/short/extended mix, alternate version, cover, medley contents, or other performance/version qualifier.
\textsc{Same means:} The records denote the same credited song rendition despite appearing on different releases
or carrying noisy metadata.
\end{quote}

\section{Construction of the two WDC datasets}
\label{app:datasets}

\paragraph{WDC-Four-Domains.} The WDC product corpus v2 \citep{primpeli2019wdc} provides four human-verified category test sets (computers, cameras, watches and shoes), each of 1,100 pairs (300 positive) over 563 to 745 products, together with training sets whose pairs carry the full offers. The non-normalized release, with the original text, contains 15,179 offers of 2,485 products. Every offer that occurs in a verified pair is retained (4,687 offers), so all 4,376 distinct verified pairs (1,198 positive, after merging repeats across files) can be scored. Of the 1,520 products with a single verified offer, 850 are retained as singletons. The other products are filled round-robin from their training offers, at most 12 per product, until the dataset holds 10,000 records. It contains 1,608 products with copies, 877 singletons (the 850 and 27 products with no spare offer) and 25,345 true pairs. Values are cleaned of the corpus's quote marks and language tags.
The dataset shares no product with the 500 test products of the WDC benchmark. Seventeen of its 2,485 products share a manufacturer code with a record of the benchmark's small split. Verified labels and identifier gold disagree
on 11 of the 4,376 pairs, the human corrections the corpus documents. Table~\ref{tab:fourdomains-all} reports the scores of the main runs over all pairs. The identifier-based gold standard supports this scoring on WDC-Four-Domains because every included product appears either with all of its retained offers or with exactly one. The verified pairs reward the recall that the entity round adds, whereas the score over all pairs also counts the sibling products that the entity round merges.

\begin{table}[tbp]
\caption{$F_1$ on WDC-Four-Domains over the verified pairs, as in the main text, and over all identifier-gold pairs.}
\label{tab:fourdomains-all}
\small
\centering
\begin{tabular}{@{}lrrrr@{}}
\toprule
 & \multicolumn{2}{c}{gpt-oss-120b} & \multicolumn{2}{c}{GPT-5-nano} \\
\cmidrule(lr){2-3}\cmidrule(lr){4-5}
Method & verified pairs $F_1$ & all pairs $F_1$ & verified pairs $F_1$ & all pairs $F_1$ \\
\midrule
LLM-CER & 0.344 & 0.033 & 0.299 & 0.026 \\
Batched pairwise prompt & 0.798 & 0.512 & 0.775 & 0.534 \\
Select prompt & 0.853 & 0.702 & 0.820 & 0.562 \\
Blueprint, record round only & 0.877 & 0.727 & 0.852 & 0.657 \\
Blueprint & 0.901 & 0.702 & 0.875 & 0.640 \\
\bottomrule
\end{tabular}
\end{table}

\paragraph{WDC-Multi.} WDC-Multi draws on four further categories of the same corpus: clothing, home and garden,
sports and outdoors, and automotive. Products with copies are drawn from clusters of 2 to 100 offers. Half of them (1,237 of 2,466) are drawn from products whose offers are written in more than one language, as detected by a seeded language identifier at probability 0.9 on titles of four or more words. Cross-language copies were chosen as hard positives because pairs selected for dissimilar titles would have been
about half identifier collisions, two different products under one code, whereas cross-language copies are
genuine duplicates. The 880 singletons are hard negatives: the nearest other products of the products with copies by TF--IDF title cosine, such as the next model number or another colorway. A product whose title is near-identical to one of the copies (cosine $\geq 0.9$, usually the same product under a second code) is skipped. Offers per product are capped at 12. The dataset holds 10,000 records and 2,466 products with copies, which yield 21,678 true pairs. About a quarter of the records are not in English (German, French, Italian, Spanish, Dutch and Greek).
Two control versions were built over the same product pool: a plain version with random copies and random singletons, and a sibling version with random copies and sibling singletons. A title-similarity matcher scores $F_1$ $0.872$, $0.822$ and $0.674$ on the plain, sibling and multilingual versions, and the select prompt with the open-weight model scores $0.885$, $0.872$ and $0.805$. Blueprint was run only on the multilingual version, after it had been chosen.
No product overlaps WDC-Four-Domains, whose products were excluded, or the test products of the WDC benchmark.

\section{Round-by-round results}
\label{app:rounds}

Table~\ref{tab:rounds} reports precision, recall and $F_1$ after the record round and after the entity round
for each of the twelve runs of Table~\ref{tab:main}, with the execution calls of each round. Most of the final $F_1$ is reached in the record round. The entity round raises recall in every run, by 0.4 to 31 points, at a cost of 1 to 10 points of precision, so that $F_1$ rises in 11 of the 12 runs. The largest cluster of any run holds 82 records (WDC, closed model). The largest gold cluster holds 15 records on WDC-Four-Domains, 12 on WDC-Multi and four on Patients.

\begin{table}[tbp]
\caption{Precision, recall and $F_1$ after the record round and after the entity round, with the execution calls of each round. WDC is scored over its labeled test pairs, WDC-Four-Domains over its verified pairs and the other datasets over all gold pairs.}
\label{tab:rounds}
\small
\begin{tabular*}{\tblwidth}{@{}LLLRRRR@{}}
\toprule
Dataset & Model & Round & Calls & P & R & $F_1$ \\
\midrule
WDC & gpt-oss-120b & record & 9,890 & 0.754 & 0.784 & 0.769 \\
 & & entity & 2,011 & 0.726 & 0.890 & 0.800 \\
 & GPT-5-nano & record & 9,890 & 0.822 & 0.572 & 0.675 \\
 & & entity & 2,682 & 0.723 & 0.886 & 0.796 \\
\midrule
WDC-4D & gpt-oss-120b & record & 9,938 & 0.901 & 0.855 & 0.877 \\
 & & entity & 3,070 & 0.848 & 0.962 & 0.901 \\
 & GPT-5-nano & record & 9,938 & 0.851 & 0.853 & 0.852 \\
 & & entity & 3,003 & 0.822 & 0.936 & 0.875 \\
\midrule
WDC-Multi & gpt-oss-120b & record & 9,957 & 0.901 & 0.766 & 0.828 \\
 & & entity & 4,189 & 0.881 & 0.820 & 0.849 \\
 & GPT-5-nano & record & 9,957 & 0.885 & 0.759 & 0.817 \\
 & & entity & 4,174 & 0.852 & 0.828 & 0.839 \\
\midrule
Citations & gpt-oss-120b & record & 49,449 & 0.975 & 0.958 & 0.966 \\
 & & entity & 44,856 & 0.965 & 0.973 & 0.969 \\
 & GPT-5-nano & record & 49,449 & 0.947 & 0.910 & 0.928 \\
 & & entity & 45,057 & 0.922 & 0.965 & 0.943 \\
\midrule
Songs & gpt-oss-120b & record & 49,093 & 0.968 & 0.989 & 0.979 \\
 & & entity & 42,534 & 0.958 & 0.993 & 0.975 \\
 & GPT-5-nano & record & 49,093 & 0.947 & 0.835 & 0.887 \\
 & & entity & 45,705 & 0.929 & 0.942 & 0.935 \\
\midrule
Patients & gpt-oss-120b & record & 49,790 & 0.791 & 0.819 & 0.805 \\
 & & entity & 45,225 & 0.774 & 0.849 & 0.810 \\
 & GPT-5-nano & record & 49,790 & 0.859 & 0.660 & 0.746 \\
 & & entity & 46,119 & 0.814 & 0.747 & 0.779 \\
\bottomrule
\end{tabular*}
\end{table}

\section{Detailed results}
\label{app:detail}

Tables~\ref{tab:main-full} and~\ref{tab:main-full-b} report precision, recall, $F_1$ and cost for every run summarized in Table~\ref{tab:main}.

\begin{table}[tbp]
\caption{End-to-end results on the three product datasets, one run per row, with every local model at low reasoning. WDC is scored over its labeled test pairs, WDC-Four-Domains over its verified pairs and WDC-Multi over all gold pairs. Blueprint rows are a record round followed by one entity round, without the selectivity condition. Cost is the list price of all calls of the run, including the design calls and the privacy filter. For Blueprint, it was recorded before the selectivity condition was applied and is therefore an upper bound.}
\label{tab:main-full}
\small
\begin{tabular*}{\tblwidth}{@{}LLLRRRR@{}}
\toprule
Dataset & Model & Method & P & R & $F_1$ & Cost (\$) \\
\midrule
WDC & gpt-oss-120b & Blueprint & 0.726 & 0.890 & \textbf{0.800} & 7.58 \\
 & & Blueprint, record round only & 0.754 & 0.784 & 0.769 & 5.66 \\
 & & Select prompt & 0.757 & 0.802 & 0.779 & 4.08 \\
 & & Batched pairwise prompt & 0.535 & 0.886 & 0.667 & 5.59 \\
 & & LLM-CER & 0.311 & 0.360 & 0.334 & 0.89 \\
 & GPT-5-nano & Blueprint & 0.723 & 0.886 & \textbf{0.796} & 6.18 \\
 & & Blueprint, record round only & 0.822 & 0.572 & 0.675 & 4.48 \\
 & & Select prompt & 0.753 & 0.672 & 0.710 & 2.90 \\
 & & Batched pairwise prompt & 0.554 & 0.886 & 0.682 & 4.85 \\
 & & LLM-CER & 0.284 & 0.386 & 0.327 & 1.07 \\
\midrule
WDC-4D & gpt-oss-120b & Blueprint & 0.848 & 0.962 & \textbf{0.901} & 8.98 \\
 & & Blueprint, record round only & 0.901 & 0.855 & 0.877 & 5.80 \\
 & & Select prompt & 0.883 & 0.825 & 0.853 & 4.06 \\
 & & Batched pairwise prompt & 0.784 & 0.812 & 0.798 & 5.71 \\
 & & LLM-CER & 0.391 & 0.307 & 0.344 & 1.28 \\
 & GPT-5-nano & Blueprint & 0.822 & 0.936 & \textbf{0.875} & 6.89 \\
 & & Blueprint, record round only & 0.851 & 0.853 & 0.852 & 4.88 \\
 & & Select prompt & 0.831 & 0.811 & 0.820 & 2.75 \\
 & & Batched pairwise prompt & 0.762 & 0.790 & 0.775 & 4.34 \\
 & & LLM-CER & 0.362 & 0.255 & 0.299 & 1.32 \\
\midrule
WDC-Multi & gpt-oss-120b & Blueprint & 0.881 & 0.820 & \textbf{0.849} & 8.70 \\
 & & Blueprint, record round only & 0.901 & 0.766 & 0.828 & 4.94 \\
 & & Select prompt & 0.919 & 0.715 & 0.805 & 3.40 \\
 & & Batched pairwise prompt & 0.629 & 0.720 & 0.671 & 4.68 \\
 & & LLM-CER & 0.385 & 0.567 & 0.459 & 0.39 \\
 & GPT-5-nano & Blueprint & 0.852 & 0.828 & \textbf{0.839} & 6.30 \\
 & & Blueprint, record round only & 0.885 & 0.759 & 0.817 & 4.17 \\
 & & Select prompt & 0.831 & 0.715 & 0.769 & 2.23 \\
 & & Batched pairwise prompt & 0.665 & 0.664 & 0.665 & 3.75 \\
 & & LLM-CER & 0.367 & 0.576 & 0.448 & 0.40 \\
\bottomrule
\end{tabular*}
\end{table}

\begin{table}[tbp]
\caption{End-to-end results on Citations, Songs and Patients, as in Table~\ref{tab:main-full}. All three are scored over all gold pairs.}
\label{tab:main-full-b}
\small
\begin{tabular*}{\tblwidth}{@{}LLLRRRR@{}}
\toprule
Dataset & Model & Method & P & R & $F_1$ & Cost (\$) \\
\midrule
Citations & gpt-oss-120b & Blueprint & 0.965 & 0.973 & \textbf{0.969} & 40.30 \\
 & & Blueprint, record round only & 0.975 & 0.958 & 0.966 & 14.09 \\
 & & Select prompt & 0.871 & 0.891 & 0.881 & 8.76 \\
 & & Batched pairwise prompt & 0.819 & 0.791 & 0.805 & 9.74 \\
 & & LLM-CER & 0.723 & 0.857 & 0.784 & 0.40 \\
 & GPT-5-nano & Blueprint & 0.922 & 0.965 & \textbf{0.943} & 28.59 \\
 & & Blueprint, record round only & 0.947 & 0.910 & 0.928 & 12.76 \\
 & & Select prompt & 0.796 & 0.938 & 0.861 & 6.86 \\
 & & Batched pairwise prompt & 0.749 & 0.685 & 0.715 & 9.28 \\
 & & LLM-CER & 0.702 & 0.854 & 0.771 & 0.45 \\
\midrule
Songs & gpt-oss-120b & Blueprint & 0.958 & 0.993 & 0.975 & 24.97 \\
 & & Blueprint, record round only & 0.968 & 0.989 & \textbf{0.979} & 12.20 \\
 & & Select prompt & 0.949 & 0.553 & 0.699 & 7.46 \\
 & & Batched pairwise prompt & 0.880 & 0.263 & 0.405 & 8.01 \\
 & & LLM-CER & 0.607 & 0.519 & 0.560 & 0.27 \\
 & GPT-5-nano & Blueprint & 0.929 & 0.942 & \textbf{0.935} & 25.02 \\
 & & Blueprint, record round only & 0.947 & 0.835 & 0.887 & 12.01 \\
 & & Select prompt & 0.862 & 0.365 & 0.513 & 6.59 \\
 & & Batched pairwise prompt & 0.806 & 0.126 & 0.218 & 8.64 \\
 & & LLM-CER & 0.545 & 0.517 & 0.531 & 0.41 \\
\midrule
Patients & gpt-oss-120b & Blueprint & 0.774 & 0.849 & \textbf{0.810} & 48.92 \\
 & & Blueprint, record round only & 0.791 & 0.819 & 0.805 & 16.56 \\
 & & Select prompt & 0.805 & 0.697 & 0.747 & 9.37 \\
 & & Batched pairwise prompt & 0.718 & 0.626 & 0.669 & 10.37 \\
 & & LLM-CER & 0.630 & 0.336 & 0.438 & 0.56 \\
 & GPT-5-nano & Blueprint & 0.814 & 0.747 & \textbf{0.779} & 33.88 \\
 & & Blueprint, record round only & 0.859 & 0.660 & 0.746 & 16.82 \\
 & & Select prompt & 0.801 & 0.683 & 0.737 & 7.67 \\
 & & Batched pairwise prompt & 0.839 & 0.555 & 0.668 & 9.04 \\
 & & LLM-CER & 0.202 & 0.345 & 0.255 & 1.45 \\
\bottomrule
\end{tabular*}
\end{table}

Table~\ref{tab:exposure-full} lists, for every design call of the twelve runs, what was sent to the hosted model and the filter calls, retries and replacements that produced it. The identity-rules calls returned 15 entity types on WDC, eight on each of the two new product datasets and one on Songs, Citations and Patients, each time with an ``other'' type except on Patients. The key-design calls returned key functions of four recurring families: an exact normalized title or name, product or publication identifiers extracted from the text, anchor tokens or character signatures of the title, and a coarse key tolerant of missing values. On Patients, the families were dates, name tokens, identifier suffixes combined with addresses and zip codes, and phonetic name signatures.

\begin{table}[tbp]
\caption{Exposure report of every design call. ``Records sent'' and ``pairs sent'' are the numbers of rewritten records and pairs in the prompt; ``filter calls'' and ``retries'' are the privacy filter's calls to the filter model and those repeated because the
validator found a surviving value; ``replaced / withheld'' are the values the validator replaced itself after the
last retry and the pairs or records withheld because they still failed the check. The identity-rules call is
shared by the two local models.}
\label{tab:exposure-full}
\small
\begin{tabular*}{\tblwidth}{@{}LLLRRRRR@{}}
\toprule
Dataset & Design call & Local model & Records sent & Pairs sent & Filter calls & Retries & Replaced / withheld \\
\midrule
WDC & identity rules & both & 400 & 100 & 104 & 52 & 7 / 0 \\
 & key design & gpt-oss-120b & 200 & 109 & 270 & 150 & 44 / 0 \\
 & key design & GPT-5-nano & 200 & 122 & 279 & 132 & 32 / 1 \\
\midrule
WDC-4D & identity rules & both & 400 & 100 & 409 & 225 & 66 / 0 \\
 & key design & gpt-oss-120b & 200 & 113 & 288 & 160 & 63 / 1 \\
 & key design & GPT-5-nano & 200 & 115 & 304 & 160 & 46 / 1 \\
\midrule
WDC-Multi & identity rules & both & 400 & 100 & 369 & 220 & 50 / 0 \\
 & key design & gpt-oss-120b & 200 & 130 & 317 & 144 & 36 / 0 \\
 & key design & GPT-5-nano & 200 & 127 & 320 & 165 & 46 / 2 \\
\midrule
Citations & identity rules & both & 400 & 99 & 116 & 45 & 10 / 1 \\
 & key design & gpt-oss-120b & 200 & 160 & 277 & 118 & 16 / 0 \\
 & key design & GPT-5-nano & 200 & 160 & 247 & 97 & 14 / 0 \\
\midrule
Songs & identity rules & both & 400 & 99 & 115 & 34 & 4 / 1 \\
 & key design & gpt-oss-120b & 200 & 152 & 209 & 53 & 4 / 0 \\
 & key design & GPT-5-nano & 200 & 153 & 224 & 55 & 2 / 0 \\
\midrule
Patients & identity rules & both & 400 & 100 & 360 & 200 & 32 / 0 \\
 & key design & gpt-oss-120b & 200 & 1,101 & 1,562 & 827 & 89 / 1 \\
 & key design & GPT-5-nano & 200 & 1,011 & 1,351 & 727 & 56 / 0 \\
\bottomrule
\end{tabular*}
\end{table}

%% file: references.bib
@inproceedings{winkler1988using,
  author    = {Winkler, William E.},
  title     = {Using the {EM} Algorithm for Weight Computation in the {Fellegi--Sunter} Model of Record Linkage},
  booktitle = {Proceedings of the Section on Survey Research Methods, American Statistical Association},
  pages     = {667--671},
  year      = {1988}
}

@book{herzog2007data,
  author    = {Herzog, Thomas N. and Scheuren, Fritz J. and Winkler, William E.},
  title     = {Data Quality and Record Linkage Techniques},
  publisher = {Springer},
  year      = {2007}
}

@article{binette2022almost,
  author  = {Binette, Olivier and Steorts, Rebecca C.},
  title   = {({A}lmost) All of Entity Resolution},
  journal = {Science Advances},
  volume  = {8},
  number  = {12},
  pages   = {eabi8021},
  year    = {2022}
}

@techreport{radford2019language,
  author      = {Radford, Alec and Wu, Jeffrey and Child, Rewon and Luan, David and Amodei, Dario and Sutskever, Ilya},
  title       = {Language Models are Unsupervised Multitask Learners},
  institution = {OpenAI},
  year        = {2019}
}

@inproceedings{reimers2019sentence,
  author    = {Reimers, Nils and Gurevych, Iryna},
  title     = {{Sentence-BERT}: Sentence Embeddings Using {Siamese} {BERT}-Networks},
  booktitle = {Proceedings of the 2019 Conference on Empirical Methods in Natural Language Processing and the 9th International Joint Conference on Natural Language Processing (EMNLP-IJCNLP)},
  pages     = {3982--3992},
  year      = {2019}
}

@inproceedings{brown2020language,
  author    = {Brown, Tom B. and Mann, Benjamin and Ryder, Nick and Subbiah, Melanie and Kaplan, Jared and Dhariwal, Prafulla and Neelakantan, Arvind and Shyam, Pranav and Sastry, Girish and Askell, Amanda and others},
  title     = {Language Models are Few-Shot Learners},
  booktitle = {Advances in Neural Information Processing Systems 33 (NeurIPS)},
  pages     = {1877--1901},
  year      = {2020}
}

@misc{bommasani2021opportunities,
  author       = {Bommasani, Rishi and Hudson, Drew A. and Adeli, Ehsan and Altman, Russ and Arora, Simran and von Arx, Sydney and Bernstein, Michael S. and Bohg, Jeannette and Bosselut, Antoine and Brunskill, Emma and others},
  title        = {On the Opportunities and Risks of Foundation Models},
  howpublished = {arXiv preprint arXiv:2108.07258},
  year         = {2021}
}

@inproceedings{ouyang2022training,
  author    = {Ouyang, Long and Wu, Jeff and Jiang, Xu and Almeida, Diogo and Wainwright, Carroll L. and Mishkin, Pamela and Zhang, Chong and Agarwal, Sandhini and Slama, Katarina and Ray, Alex and others},
  title     = {Training Language Models to Follow Instructions with Human Feedback},
  booktitle = {Advances in Neural Information Processing Systems 35 (NeurIPS)},
  pages     = {27730--27744},
  year      = {2022}
}

@misc{openai2023gpt4,
  author       = {{OpenAI} and Achiam, Josh and Adler, Steven and Agarwal, Sandhini and Ahmad, Lama and Akkaya, Ilge and Aleman, Florencia Leoni and Almeida, Diogo and Altenschmidt, Janko and Altman, Sam and others},
  title        = {{GPT-4} Technical Report},
  howpublished = {arXiv preprint arXiv:2303.08774},
  year         = {2023}
}

@inproceedings{peeters2023using,
  author    = {Peeters, Ralph and Bizer, Christian},
  title     = {Using {ChatGPT} for Entity Matching},
  booktitle = {New Trends in Database and Information Systems (ADBIS 2023 Short Papers and Workshops)},
  series    = {Communications in Computer and Information Science},
  volume    = {1850},
  pages     = {221--230},
  publisher = {Springer},
  year      = {2023},
  note      = {arXiv:2305.03423}
}

@inproceedings{peeters2025entity,
  author    = {Peeters, Ralph and Steiner, Aaron and Bizer, Christian},
  title     = {Entity Matching Using Large Language Models},
  booktitle = {Proceedings of the 28th International Conference on Extending Database Technology (EDBT)},
  pages     = {529--541},
  publisher = {OpenProceedings.org},
  year      = {2025},
  doi       = {10.48786/edbt.2025.42},
  note      = {arXiv:2310.11244}
}

@article{nananukul2024cost,
  author  = {Nananukul, Navapat and Sisaengsuwanchai, Khanin and Kejriwal, Mayank},
  title   = {Cost-Efficient Prompt Engineering for Unsupervised Entity Resolution in the Product Matching Domain},
  journal = {Discover Artificial Intelligence},
  volume  = {4},
  number  = {1},
  pages   = {56},
  year    = {2024},
  doi     = {10.1007/s44163-024-00159-8}
}

@inproceedings{fan2024batcher,
  author    = {Fan, Meihao and Han, Xiaoyue and Fan, Ju and Chai, Chengliang and Tang, Nan and Li, Guoliang and Du, Xiaoyong},
  title     = {Cost-Effective In-Context Learning for Entity Resolution: A Design Space Exploration},
  booktitle = {2024 IEEE 40th International Conference on Data Engineering (ICDE)},
  pages     = {3696--3709},
  year      = {2024},
  doi       = {10.1109/ICDE60146.2024.00284},
  note      = {arXiv:2312.03987}
}

@inproceedings{zhang2024jellyfish,
  author    = {Zhang, Haochen and Dong, Yuyang and Xiao, Chuan and Oyamada, Masafumi},
  title     = {Jellyfish: Instruction-Tuning Local Large Language Models for Data Preprocessing},
  booktitle = {Proceedings of the 2024 Conference on Empirical Methods in Natural Language Processing (EMNLP)},
  pages     = {8754--8782},
  year      = {2024},
  doi       = {10.18653/v1/2024.emnlp-main.497},
  note      = {arXiv:2312.01678}
}

@misc{zhang2024anymatch,
  author       = {Zhang, Zeyu and Groth, Paul and Calixto, Iacer and Schelter, Sebastian},
  title        = {{AnyMatch} -- Efficient Zero-Shot Entity Matching with a Small Language Model},
  howpublished = {arXiv preprint arXiv:2409.04073},
  year         = {2024}
}

@inproceedings{wang2025match,
  author    = {Wang, Tianshu and Chen, Xiaoyang and Lin, Hongyu and Chen, Xuanang and Han, Xianpei and Sun, Le and Wang, Hao and Zeng, Zhenyu},
  title     = {Match, Compare, or Select? {An} Investigation of Large Language Models for Entity Matching},
  booktitle = {Proceedings of the 31st International Conference on Computational Linguistics (COLING)},
  pages     = {96--109},
  year      = {2025},
  note      = {arXiv:2405.16884}
}

@article{fu2025llmcer,
  author  = {Fu, Jiajie and Tang, Haitong and Khan, Arijit and Mehrotra, Sharad and Ke, Xiangyu and Gao, Yunjun},
  title   = {In-Context Clustering-Based Entity Resolution with Large Language Models: A Design Space Exploration},
  journal = {Proceedings of the ACM on Management of Data},
  volume  = {3},
  number  = {4},
  pages   = {252:1--252:28},
  year    = {2025},
  doi     = {10.1145/3749170},
  note    = {{SIGMOD} 2026; arXiv:2506.02509}
}

@misc{smith2026opensanctions,
  author       = {Smith, Chandler and Sesodia, Magnus and Lindenberg, Friedrich and {Schroeder de Witt}, Christian},
  title        = {{OpenSanctions Pairs}: Large-Scale Entity Matching with {LLMs}},
  howpublished = {arXiv preprint arXiv:2603.11051},
  year         = {2026}
}

@inproceedings{steiner2026automatic,
  author    = {Steiner, Aaron and Bizer, Christian},
  title     = {Automatic End-to-End Data Integration Using Large Language Models},
  booktitle = {2026 IEEE 42nd International Conference on Data Engineering Workshops (ICDEW)},
  pages     = {142--150},
  year      = {2026},
  doi       = {10.1109/ICDEW71238.2026.00037},
  note      = {arXiv:2603.10547}
}

@misc{papadakis2026agentic,
  author       = {Papadakis, George and Korovesis, Panos and Koubarakis, Manolis and Palpanas, Themis},
  title        = {{AgenticER}: The Next Frontier in Entity Resolution},
  howpublished = {arXiv preprint arXiv:2607.27435},
  year         = {2026}
}

@article{shah2025efficient,
  author  = {Shah, Nidhibahen and Patiyara, Sreevar and Basak, Joyanta and Sahni, Sartaj and Mathur, Anup and Park, Krista and Rajasekaran, Sanguthevar},
  title   = {Efficient Record Linkage in the Age of Large Language Models: The Critical Role of Blocking},
  journal = {Algorithms},
  volume  = {18},
  number  = {11},
  pages   = {723},
  year    = {2025},
  doi     = {10.3390/a18110723}
}

@misc{wang2024uniblocker,
  author       = {Wang, Tianshu and Lin, Hongyu and Han, Xianpei and Chen, Xiaoyang and Cao, Boxi and Sun, Le},
  title        = {Towards Universal Dense Blocking for Entity Resolution},
  howpublished = {arXiv preprint arXiv:2404.14831},
  year         = {2024}
}

@article{nikoletos2025auto,
  author  = {Nikoletos, Konstantinos and Efthymiou, Vasilis and Papadakis, George and Stefanidis, Kostas},
  title   = {Auto-Configuring Entity Resolution Pipelines},
  journal = {IEEE Access},
  volume  = {13},
  pages   = {155367--155384},
  year    = {2025},
  doi     = {10.1109/ACCESS.2025.3600541},
  note    = {arXiv:2503.13226}
}

@inproceedings{wu2020zeroer,
  author    = {Wu, Renzhi and Chaba, Sanya and Sawlani, Saurabh and Chu, Xu and Thirumuruganathan, Saravanan},
  title     = {{ZeroER}: Entity Resolution using Zero Labeled Examples},
  booktitle = {Proceedings of the 2020 ACM SIGMOD International Conference on Management of Data},
  year      = {2020},
  pages     = {1149--1164}
}

@inproceedings{li2021autofj,
  author    = {Li, Peng and Cheng, Xiang and Chu, Xu and He, Yeye and Chaudhuri, Surajit},
  title     = {Auto-{FuzzyJoin}: Auto-Program Fuzzy Similarity Joins Without Labeled Examples},
  booktitle = {Proceedings of the 2021 ACM SIGMOD International Conference on Management of Data},
  year      = {2021},
  pages     = {1064--1076}
}

@inproceedings{bertin2011million,
  author    = {Bertin-Mahieux, Thierry and Ellis, Daniel P. W. and Whitman, Brian and Lamere, Paul},
  title     = {The Million Song Dataset},
  booktitle = {Proceedings of the 12th International Society for Music Information Retrieval Conference (ISMIR)},
  year      = {2011},
  pages     = {591--596}
}

@article{fellegi1969theory,
  title={A Theory for Record Linkage},
  author={Fellegi, Ivan P. and Sunter, Alan B.},
  year={1969},
  journal={Journal of the American Statistical Association},
  volume={64},
  number={328},
  pages={1183--1210}
}

@article{christophides2021overview,
  title={An Overview of End-to-End Entity Resolution for Big Data},
  author={Christophides, Vassilis and Efthymiou, Vasilis and Palpanas, Themis and Papadakis, George and Stefanidis, Kostas},
  year={2021},
  journal={ACM Computing Surveys},
  volume={53},
  number={6},
  pages={1--42}
}

@article{papadakis2020jedai,
  title={Domain-and structure-agnostic end-to-end entity resolution with {JedAI}},
  author={Papadakis, George and Tsekouras, Leonidas and Thanos, Emmanouil and Giannakopoulos, George and Palpanas, Themis and Koubarakis, Manolis},
  year={2020},
  journal={ACM SIGMOD Record},
  volume={48},
  number={4},
  pages={30--36}
}

@article{papadakis2021blocking,
  title={Blocking and Filtering Techniques for Entity Resolution: A Survey},
  author={Papadakis, George and Skoutas, Dimitrios and Thanos, Emmanouil and Palpanas, Themis},
  year={2021},
  journal={ACM Computing Surveys},
  volume={53},
  number={2},
  pages={1--42}
}

@article{paulsen2023sparkly,
  title={Sparkly: A simple yet surprisingly strong tf/idf blocker for entity matching},
  author={Paulsen, Derek and Govind, Yash and Doan, AnHai},
  year={2023},
  journal={Proceedings of the VLDB Endowment},
  volume={16},
  number={6},
  pages={1507--1519}
}

@article{li2020deepentity,
  title={Deep Entity Matching with Pre-trained Language Models},
  author={Li, Yuliang and Li, Jinfeng and Suhara, Yoshihiko and Doan, AnHai and Tan, Wang-Chiew},
  year={2020},
  journal={Proceedings of the VLDB Endowment},
  volume={14},
  number={1},
  pages={50--60}
}

@article{thirumuruganathan2021design,
  title={Deep Learning for Blocking in Entity Matching: A Design Space Exploration},
  author={Thirumuruganathan, Saravanan and Li, Han and Tang, Nan and Ouzzani, Mourad and Govind, Yash and Paulsen, Derek and Fung, Glenn and Doan, AnHai},
  year={2021},
  journal={Proceedings of the VLDB Endowment},
  volume={14},
  number={11},
  pages={2459--2472}
}

@inproceedings{peeters2023wdcmulti,
  title     = {{WDC} Products: A Multi-Dimensional Entity Matching Benchmark},
  author    = {Peeters, Ralph and Der, Reng Chiz and Bizer, Christian},
  booktitle = {Proceedings of the 27th International Conference on Extending Database Technology (EDBT)},
  year      = {2024},
  doi       = {10.48786/edbt.2024.03}
}

@article{papadakis2014metablocking,
  title={Meta-Blocking: Taking Entity Resolution to the Next Level},
  author={Papadakis, George and Koutrika, Georgia and Palpanas, Themis and Nejdl, Wolfgang},
  year={2014},
  journal={IEEE Transactions on Knowledge and Data Engineering},
  volume={26},
  number={8},
  pages={1946--1960}
}

@article{maciejewski2025progressive,
  title={Progressive Entity Matching: A Design Space Exploration},
  author={Maciejewski, Jakub and Nikoletos, Konstantinos and Papadakis, George and Velegrakis, Yannis},
  year={2025},
  journal={Proceedings of the ACM on Management of Data},
  volume={3},
  number={1},
  pages={1--25}
}

@article{elmagarmid2007duplicate,
  title={Duplicate record detection: A survey},
  author={Elmagarmid, Ahmed K. and Ipeirotis, Panagiotis G. and Verykios, Vassilios S.},
  year={2007},
  journal={IEEE Transactions on Knowledge and Data Engineering},
  volume={19},
  number={1},
  pages={1--16}
}

@article{benjelloun2009swoosh,
  title={Swoosh: a generic approach to entity resolution},
  author={Benjelloun, Omar and Garcia-Molina, Hector and Menestrina, David and Su, Qi and Whang, Steven Euijong and Widom, Jennifer},
  year={2009},
  journal={The VLDB Journal},
  volume={18},
  number={1},
  pages={255--276}
}

@book{papadakis2021four,
  title={The Four Generations of Entity Resolution},
  author={Papadakis, George and Ioannou, Ekaterini and Thanos, Emanouil and Palpanas, Themis},
  year={2021},
  publisher={Morgan \& Claypool Publishers}
}

@article{narayan2022can,
  title={Can foundation models wrangle your data?},
  author={Narayan, Avanika and Chami, Ines and Orr, Laurel J. and Re, Christopher},
  year={2022},
  journal={Proceedings of the VLDB Endowment},
  volume={16},
  number={4},
  pages={738--746}
}

@inproceedings{gravano2001approximate,
  title={Approximate String Joins in a Database (Almost) for Free},
  author={Gravano, Luis and Ipeirotis, Panagiotis G. and Jagadish, H. V. and Koudas, Nick and Muthukrishnan, S. and Srivastava, Divesh},
  booktitle={Proceedings of the 27th International Conference on Very Large Data Bases},
  pages={491--500},
  year={2001}
}

@article{walonoski2018synthea,
  title={Synthea: An approach, method, and software mechanism for generating synthetic patients and the synthetic electronic health care record},
  author={Walonoski, Jason and Kramer, Mark and Nichols, Joseph and Quina, Andre and Moesel, Chris and Hall, Dylan and Duffett, Carlton and Dube, Kudakwashe and Gallagher, Thomas A. and McLachlan, Scott},
  journal={Journal of the American Medical Informatics Association},
  volume={25},
  number={3},
  pages={230--238},
  year={2018}
}

@inproceedings{tran2013geco,
  title={{GeCo}: an online personal data generator and corruptor},
  author={Tran, Khoi-Nguyen and Vatsalan, Dinusha and Christen, Peter},
  booktitle={Proceedings of the 22nd ACM International Conference on Information \& Knowledge Management (CIKM)},
  pages={2473--2476},
  year={2013}
}

@inproceedings{christen2008febrl,
  title={Febrl: a freely available record linkage system with a graphical user interface},
  author={Christen, Peter},
  booktitle={Proceedings of the Second Australasian Workshop on Health Data and Knowledge Management},
  pages={17--25},
  year={2008}
}

@inproceedings{brinkmann2024scblock,
  title={{SC-Block}: Supervised Contrastive Blocking within Entity Resolution Pipelines},
  author={Brinkmann, Alexander and Shraga, Roee and Bizer, Christian},
  booktitle={The Semantic Web -- 21st International Conference (ESWC)},
  pages={121--142},
  year={2024},
  doi={10.1007/978-3-031-60626-7_7}
}

@inproceedings{mccallum2000efficient,
  title={Efficient clustering of high-dimensional data sets with application to reference matching},
  author={McCallum, Andrew and Nigam, Kamal and Ungar, Lyle H.},
  booktitle={Proceedings of the Sixth ACM SIGKDD International Conference on Knowledge Discovery and Data Mining},
  pages={169--178},
  year={2000}
}

@inproceedings{broder1997resemblance,
  title={On the resemblance and containment of documents},
  author={Broder, Andrei Z.},
  booktitle={Proceedings of the Compression and Complexity of Sequences},
  pages={21--29},
  year={1997},
  organization={IEEE}
}

@inproceedings{hernandez1995merge,
  title={The Merge/Purge Problem for Large Databases},
  author={Hern{\'a}ndez, Mauricio A. and Stolfo, Salvatore J.},
  booktitle={Proceedings of the 1995 ACM SIGMOD International Conference on Management of Data},
  pages={127--138},
  year={1995}
}

@article{newcombe1959automatic,
  author={Newcombe, Howard B. and Kennedy, James M. and Axford, S. J. and James, A. P.},
  title={Automatic Linkage of Vital Records},
  journal={Science},
  volume={130},
  number={3381},
  pages={954--959},
  year={1959}
}

@article{christen2012survey,
  author={Christen, Peter},
  title={A Survey of Indexing Techniques for Scalable Record Linkage and Deduplication},
  journal={IEEE Transactions on Knowledge and Data Engineering},
  volume={24},
  number={9},
  pages={1537--1555},
  year={2012}
}

@book{christen2012data,
  author={Christen, Peter},
  title={Data Matching: Concepts and Techniques for Record Linkage, Entity Resolution, and Duplicate Detection},
  publisher={Springer},
  year={2012}
}

@inproceedings{michelson2006learning,
  author={Michelson, Matthew and Knoblock, Craig A.},
  title={Learning Blocking Schemes for Record Linkage},
  booktitle={Proceedings of the 21st National Conference on Artificial Intelligence (AAAI)},
  pages={440--445},
  year={2006}
}

@inproceedings{bilenko2006adaptive,
  author={Bilenko, Mikhail and Kamath, Beena and Mooney, Raymond J.},
  title={Adaptive Blocking: Learning to Scale Up Record Linkage},
  booktitle={Sixth IEEE International Conference on Data Mining (ICDM)},
  pages={87--96},
  year={2006}
}

@inproceedings{kejriwal2013unsupervised,
  author={Kejriwal, Mayank and Miranker, Daniel P.},
  title={An Unsupervised Algorithm for Learning Blocking Schemes},
  booktitle={IEEE 13th International Conference on Data Mining (ICDM)},
  pages={340--349},
  year={2013}
}

@article{getoor2012entity,
  author={Getoor, Lise and Machanavajjhala, Ashwin},
  title={Entity Resolution: Theory, Practice \& Open Challenges},
  journal={Proceedings of the VLDB Endowment},
  volume={5},
  number={12},
  pages={2018--2019},
  year={2012}
}

@inproceedings{papadakis2011efficient,
  author={Papadakis, George and Ioannou, Ekaterini and Nieder{\'e}e, Claudia and Fankhauser, Peter},
  title={Efficient Entity Resolution for Large Heterogeneous Information Spaces},
  booktitle={Proceedings of the Fourth ACM International Conference on Web Search and Data Mining (WSDM)},
  pages={535--544},
  year={2011}
}

@article{konda2016magellan,
  author={Konda, Pradap and Das, Sanjib and {G. C.}, Paul Suganthan and Doan, AnHai and Ardalan, Adel and Ballard, Jeffrey R. and Li, Han and Panahi, Fatemah and Zhang, Haojun and Naughton, Jeff and others},
  title={Magellan: Toward Building Entity Matching Management Systems},
  journal={Proceedings of the VLDB Endowment},
  volume={9},
  number={12},
  pages={1197--1208},
  year={2016}
}

@inproceedings{saeedi2017comparative,
  author={Saeedi, Alieh and Peukert, Eric and Rahm, Erhard},
  title={Comparative Evaluation of Distributed Clustering Schemes for Multi-source Entity Resolution},
  booktitle={Advances in Databases and Information Systems (ADBIS)},
  pages={278--293},
  year={2017}
}

@article{bhattacharya2007collective,
  author={Bhattacharya, Indrajit and Getoor, Lise},
  title={Collective Entity Resolution in Relational Data},
  journal={ACM Transactions on Knowledge Discovery from Data},
  volume={1},
  number={1},
  pages={5:1--5:36},
  year={2007}
}

@article{vatsalan2013taxonomy,
  author={Vatsalan, Dinusha and Christen, Peter and Verykios, Vassilios S.},
  title={A Taxonomy of Privacy-Preserving Record Linkage Techniques},
  journal={Information Systems},
  volume={38},
  number={6},
  pages={946--969},
  year={2013}
}

@article{niknam2022role,
  author={Niknam, Mostafa and Minaei-Bidgoli, Behrouz and Dianat, Rouhollah},
  title={The Role of Transitive Closure in Evaluating Blocking Methods for Dirty Entity Resolution},
  journal={Journal of Intelligent Information Systems},
  volume={58},
  pages={561--590},
  year={2022}
}

@book{christen2020linking,
  author={Christen, Peter and Ranbaduge, Thilina and Schnell, Rainer},
  title={Linking Sensitive Data: Methods and Techniques for Practical Privacy-Preserving Information Sharing},
  publisher={Springer},
  address={Cham},
  year={2020},
  doi={10.1007/978-3-030-59706-1}
}

@article{schnell2009bloom,
  author={Schnell, Rainer and Bachteler, Tobias and Reiher, J{\"o}rg},
  title={Privacy-Preserving Record Linkage Using {Bloom} Filters},
  journal={BMC Medical Informatics and Decision Making},
  volume={9},
  pages={41},
  year={2009},
  doi={10.1186/1472-6947-9-41}
}

@article{gkoulalas2021modern,
  author={Gkoulalas-Divanis, Aris and Vatsalan, Dinusha and Karapiperis, Dimitrios and Kantarcioglu, Murat},
  title={Modern Privacy-Preserving Record Linkage Techniques: An Overview},
  journal={IEEE Transactions on Information Forensics and Security},
  volume={16},
  pages={4966--4987},
  year={2021}
}

@inproceedings{li2025papillon,
  author={Li, Siyan and Raghuram, Vethavikashini Chithrra and Khattab, Omar and Hirschberg, Julia and Yu, Zhou},
  title={{PAPILLON}: Privacy Preservation from Internet-Based and Local Language Model Ensembles},
  booktitle={Proceedings of the 2025 Conference of the Nations of the Americas Chapter of the Association for Computational Linguistics: Human Language Technologies (Volume 1: Long Papers)},
  pages={3371--3390},
  year={2025},
  doi={10.18653/v1/2025.naacl-long.173}
}

@misc{openai2025gptoss,
  author       = {{OpenAI}},
  title        = {gpt-oss-120b \& gpt-oss-20b Model Card},
  howpublished = {arXiv preprint arXiv:2508.10925},
  year         = {2025}
}

@inproceedings{zhang2026metarule,
  author={Zhang, Ziheng and Zeng, Weixin and Tang, Jiuyang and Zhao, Xiang},
  title={Unified Entity Matching under Scarce Supervision via Meta-Rule Induction and Retrieval},
  booktitle={Proceedings of the 49th International ACM SIGIR Conference on Research and Development in Information Retrieval},
  pages={2386--2397},
  year={2026},
  doi={10.1145/3805712.3809619}
}

@inproceedings{primpeli2019wdc,
  title     = {The {WDC} Training Dataset and Gold Standard for Large-Scale Product Matching},
  author    = {Primpeli, Anna and Peeters, Ralph and Bizer, Christian},
  booktitle = {Companion Proceedings of The 2019 World Wide Web Conference},
  pages     = {381--386},
  year      = {2019},
  publisher = {ACM},
  doi       = {10.1145/3308560.3316609}
}

@article{just2016patient,
  title   = {Why Patient Matching Is a Challenge: Research on Master Patient Index ({MPI}) Data Discrepancies in Key Identifying Fields},
  author  = {Just, Beth Haenke and Marc, David and Munns, Megan and Sandefer, Ryan},
  journal = {Perspectives in Health Information Management},
  volume  = {13},
  number  = {Spring},
  pages   = {1e},
  year    = {2016}
}

@article{haddock2024pseudopeople,
  title   = {Simulated data for census-scale entity resolution research without privacy restrictions: a large-scale dataset generated by individual-based modeling},
  author  = {Haddock, Beatrix and Pletcher, Alix and Blair-Stahn, Nathaniel and Keyes, Os and Kappel, Matt and Bachmeier, Steve and Lutze, Syl and Albright, James and Bowman, Alison and Kinuthia, Caroline and Burke-Conte, Zeb and Mudambi, Rajan and Flaxman, Abraham},
  journal = {Gates Open Research},
  volume  = {8},
  pages   = {36},
  year    = {2024},
  doi     = {10.12688/gatesopenres.15418.2}
}

@inproceedings{rohde2025pprl,
  title     = {Exploring Privacy-Preserving Record Linkage: A Holistic Framework for Dataset Generation and Detailed Result Analysis},
  author    = {Rohde, Florens and Christen, Victor and Rahm, Erhard},
  booktitle = {Proceedings of the VLDB 2025 Workshop on Quality in Databases (QDB)},
  year      = {2025}
}

@misc{beheshti2025leveraging,
  title  = {Leveraging Language Models for Automated Patient Record Linkage},
  author = {Beheshti, Mohammad and Gondara, Lovedeep and Zachary, Iris},
  year   = {2025},
  note   = {arXiv:2504.15261}
}

@article{carrell2013hiding,
  author={Carrell, David and Malin, Bradley and Aberdeen, John and Bayer, Samuel and Clark, Cheryl and Wellner, Ben and Hirschman, Lynette},
  title={Hiding in Plain Sight: Use of Realistic Surrogates to Reduce Exposure of Protected Health Information in Clinical Text},
  journal={Journal of the American Medical Informatics Association},
  volume={20},
  number={2},
  pages={342--348},
  year={2013},
  doi={10.1136/amiajnl-2012-001034}
}

@misc{chen2023hide,
  author={Chen, Yu and Li, Tingxin and Liu, Huiming and Yu, Yang},
  title={Hide and Seek ({HaS}): A Lightweight Framework for Prompt Privacy Protection},
  year={2023},
  howpublished={arXiv preprint arXiv:2309.03057}
}

@article{edemacu2024privacy,
  author  = {Edemacu, Kennedy and Wu, Xintao},
  title   = {Privacy Preserving Prompt Engineering: A Survey},
  journal = {ACM Computing Surveys},
  volume  = {57},
  number  = {10},
  pages   = {1--36},
  year    = {2025},
  doi     = {10.1145/3729219}
}

@article{sweeney2002kanonymity,
  author={Sweeney, Latanya},
  title={k-Anonymity: A Model for Protecting Privacy},
  journal={International Journal of Uncertainty, Fuzziness and Knowledge-Based Systems},
  volume={10},
  number={5},
  pages={557--570},
  year={2002}
}

@inproceedings{dwork2006calibrating,
  author={Dwork, Cynthia and McSherry, Frank and Nissim, Kobbi and Smith, Adam},
  title={Calibrating Noise to Sensitivity in Private Data Analysis},
  booktitle={Theory of Cryptography Conference (TCC)},
  series={Lecture Notes in Computer Science},
  volume={3876},
  pages={265--284},
  publisher={Springer},
  year={2006}
}

@inproceedings{staab2024beyond,
  author={Staab, Robin and Vero, Mark and Balunovi{\'c}, Mislav and Vechev, Martin},
  title={Beyond Memorization: Violating Privacy via Inference with Large Language Models},
  booktitle={International Conference on Learning Representations (ICLR)},
  year={2024}
}

@article{joffe2014benchmark,
  author={Joffe, Erel and Byrne, Michael J. and Reeder, Phillip and Herskovic, Jorge R. and Johnson, Craig W. and McCoy, Allison B. and Sittig, Dean F. and Bernstam, Elmer V.},
  title={A Benchmark Comparison of Deterministic and Probabilistic Methods for Defining Manual Review Datasets in Duplicate Records Reconciliation},
  journal={Journal of the American Medical Informatics Association},
  volume={21},
  number={1},
  pages={97--104},
  year={2014},
  doi={10.1136/amiajnl-2013-001744}
}

@article{culbertson2017building,
  author={Culbertson, Adam and Goel, Satyender and Madden, Margaret B. and Safaeinili, Niloufar and Jackson, Kathryn L. and Carton, Thomas and Waitman, Russ and Liu, Mei and Krishnamurthy, Ashok and Hall, Lauren and Cappella, Nickie and Visweswaran, Shyam and Becich, Michael J. and Applegate, Reuben and Bernstam, Elmer and Rothman, Russell and Matheny, Michael and Lipori, Gloria and Bian, Jiang and Hogan, William and Bell, Douglas and Martin, Andrew and Grannis, Shaun and Klann, Jeff and Sutphen, Rebecca and O'Hara, Amy B. and Kho, Abel},
  title={The Building Blocks of Interoperability: A Multisite Analysis of Patient Demographic Attributes Available for Matching},
  journal={Applied Clinical Informatics},
  volume={8},
  number={2},
  pages={322--336},
  year={2017},
  doi={10.4338/ACI-2016-11-RA-0196}
}

@article{deng2023evolving,
  author={Deng, Yu and Gleason, Lacey P. and Culbertson, Adam and Chen, Xiaotian and Bernstam, Elmer V. and Cullen, Theresa and Gouripeddi, Ramkiran and Harle, Christopher and Hesse, David F. and Kean, Jacob and Lee, John and Magoc, Tanja and Meeker, Daniella and Ong, Toan and Pathak, Jyotishman and Rosenman, Marc and Rusie, Laura K. and Shah, Akash J. and Shi, Lizheng and Thomas, Aaron and Trick, William E. and Grannis, Shaun and Kho, Abel},
  title={Evolving Availability and Standardization of Patient Attributes for Matching},
  journal={Health Affairs Scholar},
  volume={1},
  number={4},
  pages={qxad047},
  year={2023},
  doi={10.1093/haschl/qxad047}
}

@article{zech2016measuring,
  author={Zech, John and Husk, Gregg and Moore, Thomas and Shapiro, Jason S.},
  title={Measuring the Degree of Unmatched Patient Records in a Health Information Exchange Using Exact Matching},
  journal={Applied Clinical Informatics},
  volume={7},
  number={2},
  pages={330--340},
  year={2016},
  doi={10.4338/ACI-2015-11-RA-0158}
}

@article{mccoy2013matching,
  author={McCoy, Allison B. and Wright, Adam and Kahn, Michael G. and Shapiro, Jason S. and Bernstam, Elmer Victor and Sittig, Dean F.},
  title={Matching Identifiers in Electronic Health Records: Implications for Duplicate Records and Patient Safety},
  journal={BMJ Quality \& Safety},
  volume={22},
  number={3},
  pages={219--224},
  year={2013},
  doi={10.1136/bmjqs-2012-001419}
}

@article{horon2022twins,
  author={Horon, Isabelle and Martin, Joyce A.},
  title={Changes in Twin Births in the {United States}, 2019--2021},
  journal={National Vital Statistics Reports},
  volume={71},
  number={9},
  year={2022}
}

@misc{census2022mobility,
  author={{U.S. Census Bureau}},
  title={{CPS} Historical Geographic Mobility/Migration Graphs},
  year={2022},
  howpublished={\url{https://www.census.gov/library/visualizations/time-series/demo/historic.html}}
}

@techreport{onc2014patient,
  author={{Office of the National Coordinator for Health Information Technology}},
  title={Patient Identification and Matching Final Report},
  institution={U.S. Department of Health and Human Services},
  note={Prepared by Audacious Inquiry},
  year={2014}
}

@article{robertson2009probabilistic,
  author  = {Robertson, Stephen and Zaragoza, Hugo},
  title   = {The Probabilistic Relevance Framework: {BM25} and Beyond},
  journal = {Foundations and Trends in Information Retrieval},
  volume  = {3},
  number  = {4},
  pages   = {333--389},
  year    = {2009},
  doi     = {10.1561/1500000019}
}
